\documentclass[11pt,letterpaper]{article}
\usepackage[T1]{fontenc}
\usepackage{lmodern,amsmath,amssymb,amsthm,booktabs,array,enumitem}
\usepackage[margin=1in,top=.80in,bottom=.82in]{geometry}
\usepackage{microtype}
\usepackage[hidelinks]{hyperref}
\hypersetup{pdftitle={Asymptotically optimal regret in stochastic bandits via log-optimal asymptotic e-values},pdfauthor={Aaditya Ramdas},pdfsubject={Stochastic bandits, sequential allocation, and optimal growth of evidence}}
\ifdefined\pdfmapfile
 \pdfmapfile{+lm.map}\pdfmapfile{+cm.map}\pdfmapfile{+symbols.map}
\fi

\newcommand{\law}{\mathcal L}

\newcommand{\kl}{\operatorname{kl}}
\newtheorem{theorem}{Theorem}
\newtheorem{lemma}[theorem]{Lemma}
\newtheorem{proposition}[theorem]{Proposition}
\newtheorem{corollary}[theorem]{Corollary}
\newtheorem{banditcorollary}{Corollary}[theorem]
\theoremstyle{definition}

\newtheorem{definition}[theorem]{Definition}
\newtheorem*{reachdefinition}{Definition}
\theoremstyle{remark}

\setlist{topsep=5pt,itemsep=3pt,parsep=1pt}
\title{Asymptotically optimal regret in stochastic bandits\\ via log-optimal asymptotic e-values}
\author{Aaditya Ramdas\\[2pt]
  \normalsize Department of Statistics, Stanford University\\[-1pt]
  \normalsize\href{mailto:aramdas@stanford.edu}{\texttt{aramdas@stanford.edu}}}
\date{December 4, 2026}
\begin{document}
\maketitle
\vspace{-1.1em}
\begin{abstract}
The Burnetas--Katehakis lower bound on expected regret in a stochastic bandit problem requires every consistent bandit policy to pull an inferior arm $i$ at least $(\log T)/I_i$ times to first order in expectation. Here $I_i$ is the infimum of the Kullback--Leibler divergence from the law of $i$ to a law that would make it strictly best (assumed nonzero). We prove that a single anytime policy matches this bound on every instance if and only if there exists a two-arm asymptotic e-process (or e-value) that can accumulate log evidence at the optimal rate. 

This result gives us a reason to study  asymptotic e-processes (and e-values), a concept only recently introduced by Chugg et al.\ (2026) (and Ignatiadis et al.\ (2024)). We show that for i.i.d.\ testing at a fixed alternative $Q$, the supremal growth rate of any e-process (and e-value) under (pointwise strongly) asymptotic validity is $\inf_{P\in\mathcal P}D(Q\Vert P)$, which is in general larger than the nonasymptotic rate, though the supremum can be unattainable. For unknown alternatives, we precisely characterize when a single e-process (or e-value) attains these rates despite not knowing the alternative. This gives us a complete characterization of when there exists a stochastic bandit policy that can achieve the information-theoretic lower bound.

\end{abstract}

\section{Introduction}
Consider a stochastic bandit with $K$ arms. Arm $i$ returns independent rewards with unknown law $P_i$ in a known class $\law$. At each round the policy chooses one arm and observes its reward. On instance $\nu=(P_1,\ldots,P_K)$, write $\mu^\star(\nu)$ for the largest arm mean, $\Delta_i(\nu)=\mu^\star(\nu)-\mu(P_i)$ for the gap of arm $i$, and $N_i(T)$ for its number of pulls by round $T$. The expected regret is $\mathcal R_\nu(T)=\sum_i\Delta_i(\nu)\mathbb E_\nu N_i(T)$. Burnetas and Katehakis \cite{Burnetas}, extending Lai and Robbins \cite{LaiRobbins}, give the lower bound
\[
 \liminf_{T\to\infty}\frac{\mathcal R_\nu(T)}{\log T}
 \ge \sum_{i:\Delta_i(\nu)>0}\frac{\Delta_i(\nu)}{I_i(\nu)},
 \qquad I_i(\nu)=\inf_{S\in\law:\,\mu(S)>\mu^\star(\nu)}D(P_i\Vert S).
\]
The bound applies to policies with $\mathcal R_\nu(T)=o(T^\eta)$ at every instance for every $\eta>0$. Replacing $P_i$ by any law $S$ in the infimum makes $i$ uniquely best. Only pulls of $i$ distinguish these two instances, which forces the armwise lower bound $\liminf_T\mathbb E_\nu N_i(T)/\log T\ge 1/I_i(\nu)$.

\paragraph{Main contributions.}
For product models with positive information at each inferior pair, we establish two equivalences. First, a single anytime policy attains the Burnetas--Katehakis bound throughout the model if and only if a single two-arm asymptotic e-process is asymptotically log-optimal at every inferior pair (Theorem~\ref{thm:pair}). Second, we characterize the reward classes $\law$ that admit such a process, and hence such a policy, by the sizes and powers of tests on finite samples from the two arms (Corollary~\ref{cor:bandit-binary}). The proofs give constructions in both directions. Algorithm~\ref{alg:pointwise} turns the resulting process into a sampling rule.

Chugg et al.\ \cite{PostHoc} recently introduced asymptotic e-processes. The bandit problem singles out a pointwise, strongly asymptotic version. Strong validity controls the full expected evidence at late stopping times. Pointwise validity allows the starting sample size for that control to depend on the pair of arm laws, just as the regret bound concerns each fixed bandit instance. Lemma~\ref{lem:countable-arm-model} shows the consequence for bounded rewards. It gives a model in which the policy attains the classical bound, yet the best nonasymptotic e-process earns only half the required log growth at one pair.

\paragraph{From a two-arm test to a bandit policy.}
Suppose we are given a way of comparing any ordered pair of arms $(i,a)$. When $i$ is better, its evidence for declaring $i$ inferior must have expectation at most $1+o(1)$ at every sufficiently late stopping time. When $i$ is worse, its log evidence, based on $n$ observations from $i$ and $v_n$ from $a$ with $v_n/n\to\infty$, must grow at rate $I(P_i,\mu(P_a))=\inf_{S\in\law:\,\mu(S)>\mu(P_a)}D(P_i\Vert S)$ per observation from $i$. The same procedure must work without knowing either law.

Given this two-sample asymptotic e-process, how should we allocate pulls? Algorithm~\ref{alg:pointwise} chooses its comparison arm from the data and reconsiders its rivals after every pull. When the comparison arm is optimal, crossing a threshold with logarithm asymptotic to $\log T$ takes about $(\log T)/I_i(\nu)$ observations of arm $i$. Theorem~\ref{thm:policy} proves this coefficient in expectation and accounts for rounds on which the comparison arm is inferior. Section~\ref{sec:processbuild} builds the running comparison from fixed-sample two-arm e-values, which can also be obtained by reading the given process at deterministic times. Repeating the e-values on fresh blocks controls the cost of crossings that take longer than their first-order prediction.

Section~\ref{sec:lower} states the classical bound, and Section~\ref{sec:pair} formulates the characterization whose constructive direction is Algorithm~\ref{alg:pointwise} in Section~\ref{sec:pairsampling}. The converse extracts two-arm evidence from any policy attaining the bound at every instance. It remains to determine which reward models admit a common process with the required growth. Section~\ref{sec:exact-process-gap} first answers this for every countable reward class with positive information. Appendix~\ref{app:bounded-subclass} gives a class with positive information where no single policy attains the bound everywhere.

\paragraph{Growth at a fixed alternative.}
Section~\ref{sec:fixed-growth} examines the growth question for an arbitrary i.i.d. testing problem, initially allowing the procedure to depend on the alternative $Q$. Write $\mathcal P$ for the composite null. For e-values valid at every sample size, Ram and Ramdas \cite{RamGrowth} identify the best log growth per observation as the limiting numeraire rate $\Gamma(Q,\mathcal P)$. Ignatiadis, Wang and Ramdas \cite{Ignatiadis} call a sequence \emph{strongly asymptotic} if $\limsup_n\mathbb E_{P^n}E_n\le1$ for each fixed $P\in\mathcal P$. Under this condition Theorem~\ref{thm:fixed-growth} identifies the supremum as $I(Q,\mathcal P)=\inf_{P\in\mathcal P}D(Q\Vert P)$. The same two rates apply to nonasymptotic and asymptotic e-processes, respectively. Every finite positive rate below $I(Q,\mathcal P)$ is attainable almost surely. Proposition~\ref{prop:kl-sphere} gives an example with $\Gamma=0$ and $I=1$ in which the endpoint is unattainable.

\paragraph{One procedure for unknown alternatives.}
When $Q$ is unknown, Section~\ref{sec:simultaneous-p} constructs the evidence from binary tests on finite blocks. Theorem~\ref{pv:main} characterizes when a single asymptotic e-value or e-process attains prescribed lower rates $g(Q)$ throughout an alternative family. The null must admit an increasing cover $\mathcal P_m\uparrow\mathcal P$. For every positive rational $r$, the alternatives with $g(Q)>r$ must admit a countable cover by groups. For each group and each $\mathcal P_m$, some test on $k$ observations must have size at most $a$, power at least $b>a$, and Bernoulli divergence $\operatorname{kl}(b,a)>kr$. Taking $g(Q)=(I(Q,\mathcal P)-\varepsilon)_+$ characterizes simultaneous attainment to within $\varepsilon$. The same condition applies to $p$-values calibrated at shrinking levels. Appendix~\ref{app:four-notions} compares all four notions of asymptotic e-validity in \cite{Ignatiadis} and determines when weighting the fixed-time statistics over time gives the corresponding sequential guarantees.

\paragraph{Related work.}
Burnetas and Katehakis \cite{Burnetas} gave sufficient conditions for index policies to attain their lower bound. KL-based and empirical-divergence policies attain sharp bounds in specific models, including one-parameter exponential families, finitely supported laws, and the full class of laws on $[0,1]$ \cite{Cappe,Honda,Switch}. Gupta, Sethi and Agrawal \cite{Gupta} use empirical likelihood to construct scale-free bandit policies. Appendix~\ref{sec:examples} gives explicit e-processes for Bernoulli, known-variance Gaussian, and bounded rewards. The testing results build on finite-sample e-values \cite{VovkWang}, numeraire growth \cite{RamGrowth}, and the characterization of simultaneous rates for nonasymptotic e-processes \cite{RamdasChar}.

\section{The classical cost of exploring one arm}\label{sec:lower}
The target for the policy is an armwise bound. We specify the model and the consistency requirement so that both the coefficient to be matched and the alternatives that determine it are explicit.

Let $\law$ be a known class of Borel probability laws on $\mathbb R$, each with finite first absolute moment. There are $K\ge2$ arms. In an instance $\nu=(P_1,\ldots,P_K)\in\law^K$, each arm $i$ supplies independent, identically distributed rewards with law $P_i$. The streams of different arms are independent. On round $t$ a policy uses previously observed rewards, actions, and optional independent private randomness to select $A_t$. It observes only the next reward of that arm. An \emph{anytime} policy uses the same decision rule regardless of when observation ends. Write
\[
 \mu(P)=\int x\,dP(x),\qquad \mu^\star(\nu)=\max_{a\le K}\mu(P_a),\qquad
 \Delta_i(\nu)=\mu^\star(\nu)-\mu(P_i).
\]
Let $X_{i,s}$ be the $s$th reward of arm $i$. If $N_i(T)=\sum_{t=1}^T\mathbf1\{A_t=i\}$, the expected regret is
\[
 \mathcal R_\nu(T)=T\mu^\star(\nu)-\mathbb E_\nu\!\left[\sum_{t=1}^T
 X_{A_t,N_{A_t}(t)}\right]=\sum_{i=1}^K\Delta_i(\nu)\mathbb E_\nu N_i(T).
\]
An arm with zero gap is optimal. We call a policy \emph{consistent} if $\mathcal R_\nu(T)=o(T^\eta)$ for every fixed $\nu$ and every $\eta>0$. Equivalently, the same condition holds for the expected pulls of each inferior arm at every fixed instance.

For a suboptimal arm $i$, set
\begin{align}
 \mathcal H_i(\nu)&=\{S\in\law:\mu(S)>\mu^\star(\nu)\}, &
 I_i(\nu)&=\inf_{S\in\mathcal H_i(\nu)}D(P_i\Vert S). \label{eq:Iindexed}
\end{align}
Here $D(P\Vert S)=\int \log(dP/dS)\,dP$ when $P\ll S$ and is infinite otherwise. The laws in $\mathcal H_i(\nu)$ are possible replacements for \emph{arm $i$ alone}. Strict inequality ensures that the replacement makes $i$ uniquely optimal. Set $\inf\varnothing=+\infty$, $1/\infty=0$ and $1/0=+\infty$. More generally write $I(P_i,d)=\inf_{S\in\law:\mu(S)>d}D(P_i\Vert S)$ for a comparison mean $d$. Then $I_i(\nu)=I(P_i,\mu^\star(\nu))$.

Lai and Robbins \cite{LaiRobbins} established the parametric lower bound. The following is the Burnetas--Katehakis bound \cite{Burnetas} for the product model $\law^K$. Its proof uses the finite-horizon change-of-measure argument of Garivier, M\'enard and Stoltz \cite{Garivier}.

\begin{theorem}[Burnetas--Katehakis exploration lower bound]\label{thm:lower}
Every consistent policy satisfies, for each suboptimal arm of every fixed instance,
\[
 \liminf_{T\to\infty}\frac{\mathbb E_\nu N_i(T)}{\log T}\ge\frac{1}{I_i(\nu)} .
\]
Consequently $\liminf_T\mathcal R_\nu(T)/\log T\ge\sum_{i:\Delta_i(\nu)>0}\Delta_i(\nu)/I_i(\nu)$.
\end{theorem}
\begin{proof}
Fix $S\in\mathcal H_i(\nu)$ with $D(P_i\Vert S)<\infty$, and let $\nu^{i\to S}$ be the corresponding instance. By the chain rule, the divergence between the laws of the observed histories up to $T$ is $\mathbb E_\nu N_i(T)D(P_i\Vert S)$. Indeed the action kernel given the history is the same in both experiments and only a reward from $i$ contributes to the divergence. Select a round independently and uniformly from $1,\ldots,T$ and record whether its action differs from $i$. Under $\nu$ and $\nu^{i\to S}$, the probabilities of this event are respectively
\[
 p_T=1-\mathbb E_\nu N_i(T)/T,\qquad q_T=\mathbb E_{\nu^{i\to S}}[T-N_i(T)]/T.
\]
Data processing gives $\mathbb E_\nu N_i(T)D(P_i\Vert S)\ge\kl(p_T,q_T)\ge p_T\log(1/q_T)-\log2$, with $\kl$ the Bernoulli relative entropy. Consistency gives $p_T\to1$ and $q_T=o(T^{-1+\eta})$ for every $\eta>0$, since all other arms are inferior under the replacement. Divide by $\log T$, let $\eta\downarrow0$, and take the best bound over $S$. If there is no replacement with finite divergence the asserted lower bound is zero.
\end{proof}

Consistency enters when bounding $q_T$. If the policy has no obligations on other instances, playing a fixed label forever incurs zero regret whenever that label is optimal. Thus no positive instance-wise logarithmic bound can follow from a requirement at just one instance.

\section{A characterization using two-arm asymptotic e-processes}\label{sec:pair}
We now express attainment of the lower bound in terms of a test comparing two arms. Its validity protects a superior candidate from being set aside, and its growth against an inferior candidate determines how often that arm is sampled.

Assume for this section that $I(P_i,\mu(P_a))>0$ whenever $P_i,P_a\in\law$ and $\mu(P_i)<\mu(P_a)$. Infinite values are allowed. This assumption says that the classical bound has a finite exploration coefficient at every inferior pair. It holds for the Bernoulli, Gaussian, and bounded models in Appendix~\ref{sec:examples}. In the model of \emph{all} integrable reward laws one may move the mean above any $d$ by mixing an arbitrarily small amount of mass at a sufficiently large reward. The divergence from $P_i$ to this mixture tends to zero, and Theorem~\ref{thm:lower} already precludes logarithmic exploration by a consistent policy.

For an ordered pair of arms, let $X_s$ and $Y_s$ be the $s$th rewards from the candidate arm $i$ and the comparison arm $a$, respectively. Write $\mathbb P_{P_i,P_a}$ and $\mathbb E_{P_i,P_a}$ for probability and expectation on their two independent reward streams. Fix a nondecreasing sequence of positive integers $v_n$. After $n$ candidate observations and $v_n$ comparison observations, the available information is
\[
 \mathcal F_n=\sigma(X_1,\ldots,X_n,Y_1,\ldots,Y_{v_n}),\qquad
 \mathcal F_0=\{\varnothing,\Omega\}.
\]
The composite null hypothesis for the ordered comparison $(i,a)$ consists of the joint reward-stream laws
\[
 \mathcal N_{i,a}
 =\bigl\{\mathbb P_{P_i,P_a}:(P_i,P_a)\in\law^2,\ \mu(P_i)>\mu(P_a)\bigr\},
 \qquad \mathbb P_{P_i,P_a}=P_i^{\otimes\mathbb N}\otimes P_a^{\otimes\mathbb N}.
\]
Under this null the candidate $i$ is strictly better than the comparison arm $a$, so declaring $i$ inferior to $a$ is a pairwise error. Growth is required under the reverse strict ordering. Pairs with equal means have neither requirement. Recall that $\mathcal H_i(\nu)$ in \eqref{eq:Iindexed} is a family of replacements for one arm at a fixed instance, and $\mathcal N_{i,a}$ allows both arm laws to vary.

A \emph{nonasymptotic e-process for $\mathcal N_{i,a}$} is a nonnegative $(\mathcal F_n)$-adapted process $M$, with $M_0=1$, satisfying $\mathbb E_{\mathsf P}M_\tau\le1$ for every $\mathsf P\in\mathcal N_{i,a}$ and every almost surely finite stopping time $\tau$ \cite{SAVI}. In the main text, a \emph{pointwise asymptotic e-process for $\mathcal N_{i,a}$} means a strongly asymptotic e-process in Definition~\ref{def:four-processes}, namely a process for which
\begin{equation}\label{eq:process-tail}
 \limsup_{N\to\infty}\,
 \sup_{\substack{\tau\ \text{finite stopping time}\\\tau\ge N}}
 \mathbb E_{\mathsf P}M_\tau\le1
 \qquad\text{for every }\mathsf P\in\mathcal N_{i,a}.
\end{equation}
For each null law and every $\delta>0$, there must be a starting size beyond which every stopping time has expected payoff at most $1+\delta$. Chugg, Gauthier, Jordan, Ramdas and Waudby-Smith introduced asymptotic e-processes in \emph{Post-Hoc Large-Sample Statistical Inference} \cite[Definition~4.2]{PostHoc}. Their definition uses an array indexed by starting size and observation time, and takes the supremum over null laws for each fixed stopping rule. In \eqref{eq:process-tail} one process serves all starting sizes, the limit is pointwise in the null law, and the stopping rule may vary with $N$. See also Massiani, Schulze and Mollenhauer \cite{Massiani} for a formulation with separate approximation and monitoring indices.

\begin{samepage}
\begin{theorem}[Optimal regret and a two-arm asymptotic e-process]\label{thm:pair}
Fix a finite $K_0\ge2$ and suppose $v_n/n\to\infty$. The following are equivalent.
\begin{enumerate}[leftmargin=*,topsep=3pt,itemsep=2pt]
\item A single anytime policy attains, for every $\nu\in\law^{K_0}$ and each inferior arm $i$,
\begin{equation}\label{eq:pair-target}
 \lim_{T\to\infty}\frac{\mathbb E_\nu N_i(T)}{\log T}=\frac1{I_i(\nu)}.
\end{equation}
\item A single two-arm process on $(\mathcal F_n)$ is an asymptotic e-process for the composite null $\mathcal N_{i,a}$ in the sense of \eqref{eq:process-tail} and attains, at every pair with $\mu(P_i)<\mu(P_a)$,
\begin{equation}\label{eq:process-growth}
 \lim_{n\to\infty}\frac{\log M_n}{n}=I(P_i,\mu(P_a))
 \qquad \mathbb P_{P_i,P_a}\text{-almost surely}.
\end{equation}
\end{enumerate}
\end{theorem}

\end{samepage}

\paragraph{Why assume $v_n/n\to\infty$?}
If the comparison arm is optimal, extra observations from it cost zero regret. The condition $v_n/n\to\infty$ lets its mean be learned accurately enough to recover the full information per candidate observation. Theorem~\ref{thm:pair} holds for any fixed nondecreasing integer schedule with this property. The process may depend on the schedule. Appendix~\ref{app:budgets} proves the equivalence between schedules and gives the exact loss in the Gaussian model when the ratio stays bounded. In the bandit problem the policy must learn which arm to use for comparison.

\paragraph{Regret and the number of arms.}
The process uses one formula for every ordered pair. Equal means impose no condition. Existence for one $K_0$ yields an attaining policy for every finite $K$ by Theorem~\ref{thm:policy}. One can also state Theorem~\ref{thm:pair} for total regret: sharp total regret at every instance implies consistency, and equality in the sum of the armwise lower bounds then forces equality at every inferior arm.

\paragraph{An equivalent fixed-sample condition.}
One may instead construct a sequence of strongly asymptotic e-values for $\mathcal N_{i,a}$ in the terminology of Ignatiadis, Wang and Ramdas \cite[Definition~3.5 and Proposition~3.6]{Ignatiadis}. These are nonnegative statistics $E_n$ on the same prefixes, with the following validity and growth requirements:
\begin{align}
 \limsup_{n\to\infty}\mathbb E_{P_i,P_a}E_n&\le1
       &&\text{if }\mu(P_i)>\mu(P_a),\label{eq:e-valid}\\
 \frac{\log E_n}{n}&\xrightarrow{\mathbb P_{P_i,P_a}} I(P_i,\mu(P_a))
       &&\text{if }\mu(P_i)<\mu(P_a).\label{eq:e-growth}
\end{align}
We set $\log0=-\infty$. Only the lower growth bound needs to be checked. Changing the law of arm $i$ alone gives the matching upper bound (Appendix~\ref{app:classical-growth}). If $I=\infty$, every finite growth rate is eventually exceeded in probability, and an attaining policy uses $o(\log T)$ expected pulls of that arm.

\paragraph{What does an attaining process look like?}
Start with a test on $k$ rewards from the candidate $i$ and $\ell$ from the comparison arm $a$. Suppose its rejection event $D$ has probability at most $\alpha$ on a group of superior pairs and at least $\beta$ on a group of inferior pairs, where $0<\alpha<\beta<1$. Interpret the test as a bet that pays $\beta/\alpha$ on $D$ and $(1-\beta)/(1-\alpha)$ otherwise. Its expected payoff is at most one on the first group. On the second group its expected log payoff is at least $\kl(\beta,\alpha)$. Repeating the bet on disjoint blocks therefore earns at least $\kl(\beta,\alpha)/k$ per candidate pull in the limit. Repeating a fixed test on $\lfloor n/k\rfloor$ blocks uses at most $v_n$ comparison observations eventually, since $v_n/n\to\infty$.

One test need only work well for some inferior pairs. Corollary~\ref{cor:bandit-binary} says exactly when a countable collection covers every inferior pair at every rate below its KL target. At each sample size, mix the products of the active bets with fixed positive weights. As sample size increases, activate more tests and calibrate them on increasing groups of null pairs. Each fixed superior pair eventually belongs to the group on which all active bets are valid, giving \eqref{eq:e-valid}. At an inferior pair, any component covering it contributes its product times a fixed weight. The mixture therefore reaches every rate below $I(P_i,\mu(P_a))$, giving \eqref{eq:e-growth} by the matching upper bound. If $E_n$ is this mixture, $M_n=E_n/[n(n+1)]$ for $n\ge1$, with $M_0=1$, also satisfies \eqref{eq:process-tail}. Its payoff at any late stopping time is bounded by $\sum_{n\ge N} E_n/[n(n+1)]$ when stopping after size $N$, and the log cost per candidate pull tends to zero. Section~\ref{sec:processbuild} also controls the probability of a delayed threshold crossing, as needed for expected regret.

\paragraph{The triangular-array definition of Chugg et al.}
In \cite[Definition~4.2]{PostHoc}, a common adapted array $(A_k^{(m)}:k\ge m)$ is valid if, for each fixed stopping time $\tau$,
\[
 \limsup_{m\to\infty}\ \sup_{\mathsf P\in\mathcal N_{i,a}}
       \mathbb E_{\mathsf P} A_{\tau\vee m}^{(m)}\le1.
\]
Chugg et al. also describe the pointwise version, which requires the inequality for each $\mathsf P$ separately. \emph{Theorem~\ref{thm:pair} is equivalent to the existence of a single such pointwise array with the required growth on its diagonal.} More precisely, $E_m=A_m^{(m)}$ must satisfy \eqref{eq:e-growth} at every inferior pair. Given $M$ as in the theorem, take $A_k^{(m)}=M_k$. Since $\tau\vee m\ge m$, \eqref{eq:process-tail} gives the required pointwise validity. Conversely, take $\tau\equiv1$. The diagonal then satisfies \eqref{eq:e-valid}, and Section~\ref{sec:processbuild} constructs a process satisfying \eqref{eq:process-tail} and \eqref{eq:process-growth}. This equivalence concerns existence. In \eqref{eq:process-tail} the stopping rule itself may vary with $m$. For instance, under i.i.d. fair coin flips $X_k$, the process $2X_k$ satisfies the fixed-rule pointwise condition for finite $\tau$ because $\Pr(\tau>m)\to0$. Stopping at the first head at or after $m$ gives payoff two.

The original distribution-uniform definition on all of $\mathcal N_{i,a}$ is sufficient but can be too strong. Taking $\tau\equiv1$ gives $\limsup_m\sup_{\mathsf P}\mathbb E_{\mathsf P}E_m\le1$. Dividing $E_m$ by $\max\{1,\sup_{\mathsf P}\mathbb E_{\mathsf P}E_m\}$ at all sufficiently large $m$, and using one at earlier sizes, gives nonasymptotic e-values with the same rate. Lemma~\ref{lem:countable-arm-model}(b) bounds that rate by $\log2$ at a pair where the attainable bandit target is $\log4$. Appendix~\ref{app:chugg-rows} also treats growth within each fixed row. One can retain the distribution-uniform definition on each member of an increasing cover of the null. By \eqref{eq:process-tail}, the sets $\{\mathsf P\in\mathcal N_{i,a}:\sup_{\tau\ge j}\mathbb E_{\mathsf P}M_\tau\le2\}$ increase to $\mathcal N_{i,a}$. The common array $A_k^{(m)}=M_k/2$ satisfies their definition on each such set. Conversely, validity on each set implies pointwise validity on their union.

\paragraph{Can the null in \eqref{eq:process-tail} include ties?}
A process valid for $\mu(P_i)\ge\mu(P_a)$ and growing at the stated rate still suffices. Necessity can fail. With $d=\mu(P_a)$, validity at ties bounds the growth at an inferior pair by $\inf_{S\in\law:\,\mu(S)\ge d}D(P_i\Vert S)$, by changing only the candidate law as in Appendix~\ref{app:classical-growth}. For example, take the three Bernoulli laws with means $1/4,1/2,3/4$. At the pair $(1/4,1/2)$ the Burnetas--Katehakis rate is $\kl(1/4,3/4)$, while validity at $(1/2,1/2)$ caps growth at the strictly smaller $\kl(1/4,1/2)$. An attaining policy exists by Lemma~\ref{lem:countable-arm-model}(a). The two requirements differ because, after a replacement that only ties the best mean, playing the comparison arm incurs zero regret. Consistency therefore imposes no requirement to favor the replaced arm over the comparison arm. The processes for the full models in Appendix~\ref{sec:running-examples} do satisfy validity at ties.

\paragraph{Comparisons after adaptively chosen pulls.}
Equivalently, one can use a statistic $M(u,v)$ of the available prefixes at counts $(u,v)$, with $M(0,0)=1$. Require \eqref{eq:process-growth} along $(n,v_n)$. For each fixed superior candidate and each $\delta>0$, require a single $N$ such that
\[
 \mathbb E_{P_i,P_a}M\bigl(N_i(\tau),N_a(\tau)\bigr)\le1+\delta
\]
under every predictable sampling order and every finite stopping time $\tau$ at which both counts are at least $N$ almost surely. Appendix~\ref{app:budgets} proves the equivalence for arbitrary $v_n/n\to\infty$.

Appendix~\ref{app:policy-e} proves necessity by running an attaining policy on an instance with $K_0-1$ copies of the comparison arm.

\paragraph{When can the process in Theorem~\ref{thm:pair} be nonasymptotic?}
For a fixed i.i.d. null $\mathcal P$ and a fixed alternative $Q$ with finite KL-inf, Ram and Ramdas \cite[Theorem~4.1]{RamGrowth} show that weak lower semicontinuity of $G\mapsto\inf_{S\in\mathcal P}D(G\Vert S)$ at $Q$ suffices for the nonasymptotic growth rate to equal KL-inf. In the bandit problem the comparison law is also unknown. A sufficient condition for \emph{one} nonasymptotic two-arm e-process in Theorem~\ref{thm:pair} is that
\[
   \Psi(G,R)=\inf_{S\in\law:\,\mu(S)>\mu(R)}D(G\Vert S)
\]
be \emph{jointly} weakly lower semicontinuous at every inferior pair $(P_i,P_a)$. Here $G$ ranges over all probability laws on the observation space and $R$ over $\law$. Thus $G_j\Rightarrow P_i$ and $R_j\Rightarrow P_a$ must imply $\liminf_j\Psi(G_j,R_j)\ge I(P_i,\mu(P_a))$. The proof after Corollary~\ref{cor:bandit-binary} builds tests valid over the whole comparison null. Appendix~\ref{app:regular-examples} checks joint lower semicontinuity for the full Bernoulli, bounded, and known-variance Gaussian models and gives explicit nonasymptotic processes for them.

Holding $R$ fixed in this condition can miss a genuine obstruction. Add to the three Bernoulli means in the tie example above the means $q_j=1/2-1/(8j)$ for $j\ge1$. For every comparison mean in this class the nonempty one-arm improving family is compact, so its KL-inf is weakly lower semicontinuous. But the superior pairs with means $(1/2,q_j)$ approach the tied pair $(1/2,1/2)$ in total variation on every finite prefix. Nonasymptotic validity extends to that tie by truncation of the payoff. At $(1/4,1/2)$ it bounds the rate by $\kl(1/4,1/2)<\kl(1/4,3/4)$, even though the countable class admits an attaining policy by Lemma~\ref{lem:countable-arm-model}(a).

\section{An anytime policy attaining the regret bound}\label{sec:pairsampling}

We now give the policy for the constructive direction of Theorem~\ref{thm:pair}. Suppose we are given a common two-sample asymptotic e-process for ordered pairs $(i,a)$ satisfying \eqref{eq:process-tail} and \eqref{eq:process-growth}. Algorithm~\ref{alg:pointwise} chooses a comparison arm from the data and tests its rivals after each pull. Its input is a two-sample asymptotic e-process $W_{i,a}(u,v)$ evaluated at the two current sample counts. Section~\ref{sec:processbuild} constructs this input from the given process, or directly from two-sample asymptotic e-values. For the processes in Corollary~\ref{cor:native-process}, the algorithm uses their wealth directly.

\newcounter{banditalgorithm}
\par\addvspace{.8\baselineskip}
\noindent\begin{minipage}{\linewidth}
\small
\newcommand{\algpurpose}[1]{\unskip\nobreak\hfill\quad\mbox{\footnotesize\itshape #1}}
\refstepcounter{banditalgorithm}\label{alg:pointwise}
\hrule height .8pt
\vspace{4pt}
\textbf{Algorithm \thebanditalgorithm. Bandit allocation by pairwise e-processes}\par
\vspace{4pt}\hrule\vspace{4pt}
\textbf{Input.} Arms $[K]=\{1,\ldots,K\}$ and the pairwise asymptotic e-processes $W_{i,a}(n_1,n_2)$ from Proposition~\ref{prop:running} or Corollary~\ref{cor:native-process}, evaluated on $n_1$ many rewards of $i$ and $n_2$ many rewards of $a$.\par
\textbf{Estimates.} $\widehat\mu_{i,h}=h^{-1}\sum_{s=1}^h \max\{-\log(e+h),\min(X_{i,s},\log(e+h))\}$.\par
\textbf{Initialize.} $N_i(0)\gets0$ for $i\in[K]$. Break maximization ties by smallest index.\par
\begin{enumerate}[label=\arabic*.,leftmargin=2em,labelsep=.65em,topsep=4pt,itemsep=1pt,parsep=0pt]
\item \textbf{for} $t=1,2,\ldots$ \textbf{do}
\item \quad $n_i\gets N_i(t-1)$ for every $i\in[K]$ 
\item \quad $D_t\gets\{i\in[K]:n_i<\lceil\sqrt{\log(et)}\rceil\}$ \algpurpose{Find arms short of pilot data}
\item \quad \textbf{if} $D_t\ne\varnothing$ \textbf{then} $A_t\gets\min D_t$ \label{algline:pilot} \algpurpose{Ensure every arm is explored}
\item \quad \textbf{else}
\item \qquad $C_t\gets\operatorname*{arg\,max}_{a\in[K]}\widehat\mu_{a,\lceil\sqrt{\log(et)}\rceil}$ \algpurpose{Choose a comparator using pilot means}
\item \qquad \textbf{if} $n_{C_t}<\lceil\log^3(et)\rceil$ \textbf{then} $A_t\gets C_t$ \label{algline:comparator} \algpurpose{Refine the comparison mean estimate}
\item \qquad \textbf{else}
\item \qquad\quad $R_t\gets\{C_t\}\cup\{i\in[K]\setminus\{C_t\}:W_{i,C_t}(n_i,n_{C_t})<t\log^2(et)\}$ \label{algline:retain} \algpurpose{Set aside rivals the test rejects}
\item \qquad\quad $D_t'\gets\{i\in R_t\setminus\{C_t\}:n_i<\lceil\log^3(et)\rceil\}$ \algpurpose{Find rivals needing more observations}
\item \qquad\quad \textbf{if} $D_t'\ne\varnothing$ \textbf{then} $A_t\gets\min D_t'$ \label{algline:rival} \algpurpose{Gather evidence on a retained rival}
\item \qquad\quad \textbf{else} $A_t\gets\operatorname*{arg\,max}_{a\in R_t}\widehat\mu_{a,\lceil\log^3(et)\rceil}$ \label{algline:exploit} \algpurpose{Use the largest retained rival mean estimate}
\item \qquad\quad \textbf{end if}
\item \qquad \textbf{end if}
\item \quad \textbf{end if}
\item \quad Pull $A_t$ and record $X_{A_t,n_{A_t}+1}$. \algpurpose{Update the observed history}\\
\phantom{\quad}Set $N_i(t)\gets n_i+\mathbf 1\{i=A_t\}$ for $i\in[K]$.
\item \textbf{end for}
\end{enumerate}
\hrule height .8pt
\end{minipage}
\par\addvspace{.8\baselineskip}

\begin{theorem}[Regret of Algorithm~\ref{alg:pointwise}]\label{thm:policy}
Use the score in Proposition~\ref{prop:running} constructed from the common process of Theorem~\ref{thm:pair}, or the direct comparison in Corollary~\ref{cor:native-process} for the corresponding reward model. For any finite $K\ge2$ and every $\nu\in\law^K$, Algorithm~\ref{alg:pointwise} satisfies
\[
 \lim_{T\to\infty}\frac{\mathbb E_\nu N_i(T)}{\log T}
       =\frac{1}{I_i(\nu)}\quad(\Delta_i(\nu)>0),\qquad
 \lim_{T\to\infty}\frac{\mathcal R_\nu(T)}{\log T}
       =\sum_{i:\Delta_i(\nu)>0}\frac{\Delta_i(\nu)}{I_i(\nu)} .
\]
\end{theorem}

The clipped means require only a finite first absolute moment. In the Bernoulli, known-variance Gaussian and full bounded models of Appendix~\ref{sec:running-examples}, the input is a nonasymptotic e-process that updates after every pull.

At round $t$ the first $\lceil\sqrt{\log(et)}\rceil$ observations from each arm determine $C_t$.
The longer prefix of $\lceil\log^3(et)\rceil$ observations supplies the comparison data and permits an accurate final choice among retained arms. When $C_t$ is optimal, the log score against an inferior arm $i$ grows at rate $I_i(\nu)$ per observation from $i$. The logarithm of the threshold $t\log^2(et)$ is $\log t+2\log\log(et)$, which gives the first-order budget $(\log t)/I_i(\nu)$. Two bounds in Proposition~\ref{prop:running} justify this calculation. Under a superior candidate they make false exclusions summable over rounds. Under an inferior candidate they control the expected number of additional pulls when its score grows slowly. Appendix~\ref{app:e-policy} proves the resulting upper bound, including the cost of selecting an inferior comparison arm. Theorem~\ref{thm:lower} gives equality. The proof covers multiple optimal arms and gives $o(\log T)$ expected pulls when $I_i(\nu)=\infty$.

\subsection{From two-sample asymptotic e-values to the running e-process}\label{sec:processbuild}
Here we take as given two-sample strongly asymptotic e-values $E_h$ satisfying \eqref{eq:e-valid} and \eqref{eq:e-growth} and construct the running comparison for Algorithm~\ref{alg:pointwise}. Section~\ref{sec:exact-process-gap} supplies them for countable reward classes. Section~\ref{sec:two-arm-binary} gives the necessary and sufficient condition for their existence in a general reward class and constructs them whenever that condition holds. A process satisfying Theorem~\ref{thm:pair} also supplies these inputs through its values at deterministic times.

Use $h$ candidate and $h^2$ comparison observations per block, transferring the input to this schedule by Appendix~\ref{app:budgets} if necessary. Almost sure growth alone gives no bound on the expected time to cross a threshold. For example, start a growing likelihood-ratio martingale after an independent, almost surely finite delay with infinite mean, holding one unit of wealth until then. Its limiting log rate is unchanged, yet its expected time to reach any level greater than one is infinite. Repeating the e-values on fresh blocks gives the lower-tail bound needed for expected regret, as well as validity when the policy inspects the process at adaptively chosen arm counts.

\begin{proposition}[A running comparison with reliable threshold crossings]
\label{prop:running}
Suppose $E_n$ satisfies \eqref{eq:e-valid} and \eqref{eq:e-growth}. For
$h=1,2,\ldots$, use $h$ fresh candidate observations and $h^2$ fresh
comparison observations to compute $E_h^{(h)}$. The cumulative sample sizes
after block $j$ are
\[
 s_j=\sum_{h=1}^j h=\tfrac12j(j+1),\qquad
 d_j=\sum_{h=1}^j h^2=\tfrac16j(j+1)(2j+1),\qquad s_0=d_0=0 .
\]
Starting with $V_0=Z_0=1$, update the comparison at the completion of
each block by
\begin{equation}\label{eq:running-update}
 B_h=\frac{1+\min(E_h^{(h)},e^{h^2})/2}{2},\qquad
 V_j=V_{j-1}B_j,\qquad Z_j=\frac{V_j}{j(j+1)}\quad(j\ge1).
\end{equation}
For arm counts $(u,v)$, define the score in Algorithm~\ref{alg:pointwise} by
\[
 J(u,v)=\max\{j\ge0:s_j\le u,\ d_j\le v\},\qquad
 W_{i,a}(u,v)=Z_{J(u,v)}(i,a),
\]
where $Z_j(i,a)$ uses arm $i$ for the candidate blocks and arm $a$ for the comparison blocks.
At each fixed superior pair there is a finite constant $C_{P_i,P_a}$ with
\begin{equation}\label{eq:running-tail}
 \mathbb E_{P_i,P_a}\sup_{j\ge L} Z_j\le C_{P_i,P_a}/L
 \qquad(L\ge1).
\end{equation}
In particular the supremum over the entire sequence has finite expectation.
If the input is a nonasymptotic e-value at every $h$, one can take $C_{P_i,P_a}=1$.
At each fixed inferior pair, for every $0<r<I(P_i,\mu(P_a))$ there
is a $c>0$ such that, eventually,
\begin{equation}\label{eq:running-power}
 \mathbb P_{P_i,P_a}\!\left(\log Z_j<r s_j\right)\le e^{-cj}.
\end{equation}
\end{proposition}
The proof is in Appendix~\ref{app:running}. Each new completed block multiplies the previous wealth by one additional factor. The bound on the supremum allows the policy to reuse observations from an arm in several pairwise comparisons. It also allows the comparison arm to change at every round.

\section{When optimal regret requires an asymptotic e-process}\label{sec:exact-process-gap}

Algorithm~\ref{alg:pointwise} reduces the design of an optimal policy to the construction of its two-arm input. Can the e-process in Theorem~\ref{thm:pair} always have expected payoff at most one from the first observation? The nonasymptotic constructions in Appendix~\ref{sec:examples} achieve this for several familiar reward models. The following result gives a bounded model in which imposing this requirement cuts the best possible growth rate in half.

\begin{lemma}[When nonasymptotic validity reduces the growth rate]\label{lem:countable-arm-model}\leavevmode
\begin{enumerate}[label=(\alph*),leftmargin=*,topsep=3pt,itemsep=2pt]
\item Fix $v_n/n\to\infty$. For every countable class of integrable reward laws, a single two-arm asymptotic e-process attains $I(P_i,\mu(P_a))$ almost surely at every inferior pair.
\item There is a countable reward class supported on $[0,2]$ on which Algorithm~\ref{alg:pointwise} attains the classical regret bound at every instance, yet at one inferior pair the target rate is $\log4$ and the greatest rate attainable by a nonasymptotic e-process is $\log2$.
\end{enumerate}
\end{lemma}

\begin{proof}
For (a), enumerate the superior and inferior pairs separately. A likelihood ratio with a mixture over inferior pairs in its numerator can be calibrated against each of the first $m$ superior pairs. Letting $m$ grow sufficiently slowly gives a common asymptotic e-value satisfying \eqref{eq:e-valid}--\eqref{eq:e-growth}; Appendix~\ref{app:countable} gives the construction and the upgrade to almost sure process growth.

For (b), write $U=\operatorname{Unif}[0,1]$ and take
\[
 \law=\{U,\delta_1,R_\star,R_2,R_3,\ldots\},\qquad
 R_\star=\tfrac14 U+\tfrac34\delta_2,\qquad
 R_m=\tfrac12\operatorname{Unif}[1/m,1]+\tfrac12\delta_2 .
\]
A strict mean gap on $[0,2]$ implies positive information by Pinsker's inequality. Part (a) and Theorem~\ref{thm:policy} therefore give an attaining policy on every finite product of this class.

Take $(P_i,P_a)=(U,\delta_1)$. Precisely $R_\star$ and the $R_m$ have mean greater than one. The divergence from $U$ to $R_\star$ is $\log4$, whereas $D(U\Vert R_m)=\infty$ because $R_m$ omits an interval of positive $U$-mass. Thus $I(U,1)=\log4$.

Let $M_n$ be any nonasymptotic e-process for the comparison null, and fix $n$. Then $\mathbb E_{R_m,\delta_1}M_n\le1$ for every $m$. As $m\to\infty$, $R_m$ converges in total variation to $R=(U+\delta_2)/2$. Applying total variation convergence to each truncation of $M_n$ on the fixed prefixes gives $\mathbb E_{R,\delta_1}M_n\le1$. Since $R^{\otimes n}\ge 2^{-n}U^{\otimes n}$, it follows that $\mathbb E_{U,\delta_1}M_n\le2^n$. For any $s>\log2$, Markov's inequality bounds the probability of $M_n\ge e^{ns}$ by $e^{-n(s-\log2)}$. Borel--Cantelli gives $\limsup_n n^{-1}\log M_n\le\log2$ almost surely.

The ceiling is attained. In the paired filtration, set $M_0=1$ and
\[
 M_n=2^n\,\mathbf1\{Y_1=1,\ X_1,\ldots,X_n\in[0,1]\},\qquad n\ge1 .
\]
If the comparison law differs from $\delta_1$, it assigns zero mass to $1$ and all subsequent payoffs vanish almost surely. If the comparison law is $\delta_1$, every superior candidate places at most half its mass on $[0,1]$. The displayed process is therefore a nonnegative supermartingale under each null pair. Under $(U,\delta_1)$ its value is $2^n$ almost surely. For adaptive interleaving, display zero at positive times until the first comparison reward arrives, then use the same formula at the current candidate count. Under $P_a=\delta_1$ the displayed wealth is dominated by $2^{N_i(t)}\mathbf1\{X_1,\ldots,X_{N_i(t)}\in[0,1]\}$, a null supermartingale. Under any other comparison law it is zero at every positive time.
\end{proof}

The loss comes from what nonasymptotic validity requires at a \emph{fixed} sample size. Every $R_m$ must satisfy the expectation bound at that same size, so the bound extends to their limit $R$ even though $R\notin\law$. Under asymptotic validity the required starting size can depend on $m$.

\paragraph{When does nonasymptotic validity attain KL-inf?}
For a nonempty i.i.d. null $\mathcal P$ on a Polish space, write $\Phi(G)=\inf_{S\in\mathcal P}D(G\Vert S)$. Ram and Ramdas \cite[Theorem~4.1 and Proposition~7.1]{RamGrowth} show that if $\Phi(Q)<\infty$ and $\Phi$ is weakly lower semicontinuous at $Q$, then the limiting numeraire rate is $\Phi(Q)$. They attain it at a fixed $Q$ by a test supermartingale in a block filtration. The continuity condition means that $G_j\Rightarrow Q$ implies $\liminf_j\Phi(G_j)\ge\Phi(Q)$. Weak compactness of $\mathcal P$ suffices. The rate identity can also hold when lower semicontinuity fails \cite[Proposition~5.5]{RamGrowth}. Lemma~\ref{lem:countable-arm-model}(b) gives an explicit failure for the one-arm improving null at $d=1$. Indeed $U_m=\operatorname{Unif}[1/m,1]$ tends to $U$ in total variation, yet
\[
 \Phi(U_m)\le D(U_m\Vert R_m)=\log2 < \log4=\Phi(U).
\]
For the full Bernoulli, bounded, and known-variance Gaussian models, the condition holds at each inferior law with finite information when the comparison mean is fixed (Appendix~\ref{app:regular-examples}). The bandit algorithm also needs one process for unknown arm laws and a bound on delayed threshold crossings. Corollary~\ref{cor:native-process} supplies both.

\paragraph{Does positive information suffice in Theorem~\ref{thm:pair}?}\label{sec:counterexample}
Theorem~\ref{thm:lower} gives each inferior arm its own lower bound. Theorem~\ref{thm:pair} asks when \emph{one policy} attains all these bounds. Positivity of every information number guarantees a finite coefficient in the lower bound. It does not guarantee that a common optimal process exists. Appendix~\ref{app:bounded-subclass} exhibits a subclass of the laws on $[0,1]$ in which, against the same comparison arm, the target is $\log2$ for candidate laws of finite support and $\log4$ for candidate laws of infinite support. The required pull coefficients are therefore $1/\log2$ and $1/\log4$ on two dense sets of laws. No policy can attain these coefficients everywhere. At each finite horizon its expected pull count is continuous in the candidate law in total variation. The Baire category theorem rules out an everywhere discontinuous pointwise limit for the normalized counts on this space.

Corollary~\ref{cor:native-process} and the bounded-reward result of Garivier et al.\ \cite{Switch} both compute the benchmark over the full class of laws on $[0,1]$. Restricting the reward class removes possible improving replacements and can increase $I(P_i,\mu(P_a))$. A policy sharp for the full class can consequently pull an inferior arm more often than the restricted bound allows. The smaller class in Appendix~\ref{app:bounded-subclass} has a countable observation alphabet but uncountably many reward laws. Lemma~\ref{lem:countable-arm-model}(a) assumes the class of \emph{laws} is countable.

\section{Optimal growth rate for asymptotic e-values  (fixed alternative)}
\label{sec:fixed-growth}

The preceding bandit example gives two different rates for the same comparison, depending on when validity is required. We now identify both rates for a general i.i.d. testing problem, starting with the case where the alternative is known. Suppose
that the observations are i.i.d.\ from a law on a standard Borel space
(for example, a Euclidean space or a countable alphabet). Let
\(\mathcal P\) be a nonempty family of null laws. For this section the
alternative \(Q\notin\mathcal P\) is fixed and known when designing the
statistic. Define
\[
 I(Q,\mathcal P)=\inf_{P\in\mathcal P}D(Q\Vert P).
\]
Write \(P^n\) for the law of \(n\) independent observations. In the main text a \emph{pointwise asymptotic e-value} means a \emph{strongly asymptotic} e-value in the sense of Ignatiadis, Wang and Ramdas \cite{Ignatiadis}. It is a sequence \(E_n\ge0\) such that
\(\limsup_n\mathbb E_{P^n}E_n\le1\) for each \(P\in\mathcal P\).
Appendix~\ref{app:four-notions} compares this definition with the other three. A finite-sample e-value satisfies the expectation bound at every \(n\)
under every \(P\in\mathcal P\).

For finite-sample e-values the benchmark is the limiting numeraire growth
rate
\begin{equation}\label{eq:fixed-numeraire}
 \Gamma(Q,\mathcal P)=
 \sup_{k\ge1}\ \sup_{\substack{B>0,\ |\log B|\ {\rm bounded}\\
                        \sup_{P\in\mathcal P}\mathbb E_{P^k}B\le1}}
                  \frac1k\mathbb E_{Q^k}\log B .
\end{equation}
Here \(B\) is a bet based on \(k\) observations. Its normalized expected
log is the almost sure growth rate obtained by repeating it on disjoint
blocks. Conversely, a bet valid at time \(n\) is itself an \(n\)-observation
bet. Maximizing expected log at each \(n\) and letting \(n\) grow gives
\eqref{eq:fixed-numeraire} by superadditivity. Ram and Ramdas identify
this quantity and show that it can be strictly smaller than
\(I(Q,\mathcal P)\) \cite{RamGrowth}. For clarity about probabilistic growth, suppose a finite-sample valid $E_n$ exceeds $e^{nr}$ with probability tending to one under $Q$. The bounded bet $(1+\min(E_n,e^{nr}))/2$ is still valid and its expected log is at least $(1-o(1))nr-\log2$. Thus the same $\Gamma(Q,\mathcal P)$ also caps lower growth in probability. The same supremum holds for nonasymptotic e-processes. Indeed, at time $n$ take the product of a fixed admissible $k$-observation bet over the first $\lfloor n/k\rfloor$ disjoint blocks and give it weight $1/[n(n+1)]$. Each product has null expectation at most one, so the expected supremum of the weighted products over $n\ge1$ is at most one. With initial value one this gives a nonasymptotic e-process, and the strong law yields growth $k^{-1}\mathbb E_{Q^k}\log B$ per observation. Allowing the starting time for
calibration to depend on the particular null law changes the supremum.

\begin{theorem}[Fixed-alternative growth]\label{thm:fixed-growth}
The supremum of achievable lower growth rates at \(Q\) for pointwise
asymptotic e-values is \(I(Q,\mathcal P)\). The following statements make this precise.
\begin{enumerate}
\item Every such sequence satisfies
\(\limsup_n n^{-1}\log E_n\le I(Q,\mathcal P)\) almost surely under
\(Q^\infty\).
\item For each finite \(0<r<I(Q,\mathcal P)\) there exists a sequence
with \(\mathbb E_{P^n}E_n\le1\) eventually for each fixed \(P\in\mathcal P\)
and \(n^{-1}\log E_n\to r\), both almost surely and in \(L^1(Q^\infty)\).
If \(0<I(Q,\mathcal P)<\infty\) and its infimum is not attained, the
same statement holds at \(r=I(Q,\mathcal P)\).
\end{enumerate}
A rate of zero is attained by \(E_n=1\). An infinite supremum guarantees every finite rate. The same statements hold for asymptotic e-processes with \eqref{eq:process-tail} on the one-stream filtration: discounting by $1/[n(n+1)]$ gives the optional guarantee with the same limiting rate.
\end{theorem}

\begin{proof}
For the upper bound, fix \(P\in\mathcal P\) with \(D(Q\Vert P)<\infty\)
and set \(L_n=dQ^n/dP^n\). Under \(Q^\infty\), \(L_n>0\) and the strong
law gives \(n^{-1}\log L_n\to D(Q\Vert P)\). Eventually
\(\mathbb E_{Q^n}(E_n/L_n)\le\mathbb E_{P^n}E_n\le2\).
Markov's inequality and Borel--Cantelli therefore give
\(\limsup_n n^{-1}\log(E_n/L_n)\le0\) almost surely. Apply this to a
countable sequence of null laws approaching the infimum. If all
divergences are infinite the upper bound is immediate.

For achievability, we construct events \(A_n\) on which the empirical
frequencies look like those of \(Q\). We will use the two properties
\begin{equation}\label{eq:Q-typical}
 Q^\infty(A_n\ \text{eventually})=1,\qquad
 \liminf_n -\frac1n\log P^n(A_n)\ \ge\ D(Q\Vert P)
 \quad\text{for every fixed }P.
\end{equation}
Here is one construction. Enumerate a countable generating algebra of
measurable sets as \(C_1,C_2,\ldots\), repeating sets if the algebra is
finite. Let \(A_n\) require the empirical frequencies of \(C_1,\ldots,C_n\)
each to be within \(n^{-1/4}\) of its \(Q\)-probability. Hoeffding's
inequality gives \(Q^n(A_n^c)\le2n\exp(-2\sqrt n)\), proving the first
claim. For any fixed finite partition \(\pi\) with cells in the algebra,
all its cells occur in the list eventually. Write \(Q_\pi,P_\pi\) for
the vectors of cell probabilities. Under \(P^n\) the probability of an
empirical cell vector \(v\) is at most \(\exp[-nD(v\Vert P_\pi)]\), by
the multinomial formula, and there are at most \((n+1)^{|\pi|}\) such
vectors. On \(A_n\) each cell frequency approaches its target within
\(n^{-1/4}\). Lower semicontinuity of finite-alphabet KL gives the
second bound in \eqref{eq:Q-typical} with \(D(Q_\pi\Vert P_\pi)\) on
the right. Taking the supremum over these partitions gives
\(D(Q\Vert P)\), by the finite-partition characterization of relative
entropy. An empirical-neighborhood proof based on Sanov's theorem
underlies the goodness-of-fit results of Zhu et al.\ \cite{Zhu}.

Now let \(E_n=(1+e^{nr}\mathbf1_{A_n})/2\). For each null law \(P\),
the strict inequality \(r<D(Q\Vert P)\) in \eqref{eq:Q-typical} gives
\(e^{nr}P^n(A_n)\to0\), hence eventual e-validity. Under \(Q^\infty\)
the event \(A_n\) occurs eventually almost surely. The normalized log
converges to \(r\) and lies between \(-(\log2)/n\) and \(r\), which
also proves convergence in mean. The argument needs only the strict
inequality for each individual \(P\), so it also applies at a finite
unattained infimum.
\end{proof}

\begin{proposition}[The supremum can fail to be attained]\label{prop:kl-sphere}
On the positive integers let \(Q(k)=2^{-k}\) and
\(\mathcal P=\{P:D(Q\Vert P)\ge1\}\). Then
\(\Gamma(Q,\mathcal P)=0\) and \(I(Q,\mathcal P)=1\). Every rate
\(r<1\) with \(r\ge0\) is achievable by a pointwise asymptotic e-value,
but no such sequence attains a lower rate of one in \(Q\)-probability.
\end{proposition}

\begin{proof}
Give the set of laws on the positive integers its total variation metric.
The set \(C=\{P:D(Q\Vert P)\le1\}\) is complete, since relative entropy
is lower semicontinuous and the probability simplex is closed in
\(\ell^1\). Inside \(C\) the sphere \(S=\{P:D(Q\Vert P)=1\}\) is dense.
Indeed, starting at a law with divergence below one, reduce the mass at
one far-tail atom \(k\) and transfer the difference to atom 1. All atom
masses were positive. This changes total variation by at most \(P(k)\),
yet the divergence varies continuously and goes to infinity as the new
mass at \(k\) decreases to zero. Thus it passes through one.
The strict sublevel \(\{D(Q\Vert P)<1\}\) is dense as well, by mixing a
law in \(C\) with a small amount of \(Q\) and using convexity in \(P\).

In particular \(Q\) is a total variation limit of null laws. Any
nonnegative finite-sample e-value valid on the null also has expectation
at most one under \(Q^n\), first for bounded payoffs by continuity and
then for general payoffs by truncation. This gives \(\Gamma=0\).
The sphere is nonempty, so \(I=1\), and Theorem~\ref{thm:fixed-growth}
gives all strict subrates.

For the endpoint, suppose \(E_n\) attains lower rate one in probability.
For each \(m\) the set
\[
 F_m=\{P\in C:\mathbb E_{P^n}E_n\le2\text{ for all }n\ge m\}
\]
is closed by the same truncation argument. Asymptotic e-validity implies
\(S\subseteq\bigcup_m F_m\). The sphere is a dense countable
intersection of relatively open sets, namely
\(C\cap\{D(Q\Vert P)>1-1/j\}\) for \(j=1,2,\ldots\).
By the Baire category theorem, some \(F_m\) contains a nonempty
relatively open subset of \(C\). Density of the strict sublevel places
an \(R\) with \(D(Q\Vert R)<1\) in that subset. Eventual expectation
at most two under \(R^n\) gives the almost sure upper bound
\(D(Q\Vert R)\) by the likelihood-ratio argument above. This
contradicts a lower rate of one in probability.
\end{proof}

\section{One test that is efficient at every alternative}\label{sec:simultaneous-p}

Section~\ref{sec:fixed-growth} allowed the procedure to depend on $Q$. A bandit policy must use the same comparison for unknown arm laws. We now ask when one can construct a single procedure for an i.i.d. stream with a prescribed lower rate $g(Q)\in[0,\infty]$ at every $Q$ in a family $\mathcal Q$. The observations are i.i.d. on a common measurable space, the null family $\mathcal P$ is nonempty and disjoint from $\mathcal Q$, and $P^n=P^{\otimes n}$. For example, an additive tolerance $\varepsilon>0$ gives
\[
 I(Q)=\inf_{P\in\mathcal P}D(Q\Vert P),\qquad
 g(Q)=(I(Q)-\varepsilon)_+ .
\]
At $I(Q)=\infty$ this choice asks for growth beyond every finite rate. To request approximation only up to a finite benchmark $M$, one may instead set $g(Q)=(\min\{I(Q),M\}-\varepsilon)_+$. 
\begin{reachdefinition}[Reaching a prescribed rate]
For an e-value $E_n$, put $Z_n=n^{-1}\log E_n$. For a $p$-value $p_n$, put $Z_n=-n^{-1}\log p_n$, with $\log0=-\infty$. We say the sequence \emph{reaches $g$ in probability} if
\[
  \text{for every }Q\in\mathcal Q\text{ and every finite }0<r<g(Q),
  \qquad \lim_{n\to\infty} Q^n(Z_n<r)=0 .
\]
It \emph{reaches $g$ almost surely} if, for each $Q$ with $g(Q)>0$,
$Q^\infty(\liminf_{n\to\infty} Z_n\ge g(Q))=1$. An unqualified \emph{reaches} means in probability. At $g(Q)=0$ the lower-rate requirement is vacuous. At $g(Q)=\infty$ it applies to every finite $r>0$.
\end{reachdefinition}

For $p$-values this exponent is one half of the usual Bahadur slope when the latter exists \cite{Bahadur}. The interpretation of a very small $p$-value depends on its calibration at small significance levels.

\subsection{What validity at each fixed level implies}

To connect this question with $p$-values, we first examine what can be learned from tests at fixed significance levels. The usual definition of an asymptotic $p$-value requires
\begin{equation}\label{pv:ordinary}
 \limsup_{n\to\infty}P^n(p_n\le u)\le u
 \qquad(P\in\mathcal P,\ 0<u<1).
\end{equation}
This is the pointwise formulation of Ignatiadis, Wang and Ramdas \cite[Proposition~3.10]{Ignatiadis}. Uniform asymptotic validity puts $\sup_{P\in\mathcal P}$ inside the limit at each fixed $u$. Write $F_{n,P}(u)=P^n(p_n\le u)$. By monotonicity, \eqref{pv:ordinary} is already equivalent to
\[
  \lim_{n\to\infty}\sup_{0<u<1}\bigl(F_{n,P}(u)-u\bigr)_+=0
  \qquad\text{for each }P\in\mathcal P .
\]
Indeed, rounding $u$ up to a grid point of mesh $1/J$ bounds the excess by the largest grid excess plus $1/J$, where $F_{n,P}(1)\le1$. First let $n\to\infty$ with $J$ fixed, then let $J\to\infty$. The same argument works with a supremum over $P$ throughout. Thus an additive error bound uniform over levels still leaves substantial freedom at levels of order $e^{-nr}$.

\begin{proposition}\label{pv:weakprop}
There is one sequence satisfying \eqref{pv:ordinary} and reaching $g$ if and only if there are events $D_n$ such that $P^n(D_n)\to0$ for every $P\in\mathcal P$ and $Q^n(D_n)\to1$ for every $Q$ in $\mathcal Q_+=\{Q\in\mathcal Q:g(Q)>0\}$. Under this condition the same $p$-value sequence can attain an infinite lower rate at every $Q\in\mathcal Q_+$.
\end{proposition}
\begin{proof}
Given $p_n$, take $D_n=\{p_n\le e^{-\sqrt n}\}$. For every fixed $u>0$, eventually $P^n(D_n)\le P^n(p_n\le u)$, so its upper limit is at most $u$. Under each $Q\in\mathcal Q_+$, a positive rate implies $Q^n(D_n)\to1$. Conversely, report $p_n=e^{-n^2}$ on $D_n$ and $p_n=1$ otherwise. This satisfies \eqref{pv:ordinary} and has normalized negative log equal to $n$ on $D_n$.
\end{proof}

The condition in Proposition~\ref{pv:weakprop} has a finite-block formulation. There must be increasing covers $\mathcal P_m\uparrow\mathcal P$ and $\mathcal G_m\uparrow\mathcal Q_+$ such that for every $m$ with both sets nonempty there are a block length $k$ and an event $D$ on $k$ observations with
\[
                 \sup_{P\in\mathcal P_m}P^k(D)
                    <\inf_{Q\in\mathcal G_m}Q^k(D).
\]
For necessity, group the laws by the time after which all rejection probabilities in the proposition stay below $1/4$ or above $3/4$, respectively. For sufficiency, split the observations into disjoint blocks and compare the fraction falling in $D$ with the midpoint of the two bounds. For fixed $m$, both error probabilities tend to zero uniformly over the corresponding groups by Hoeffding's inequality. Choose the starting sample size for stage $m$ so that both are at most $1/m$ throughout that stage. Every fixed law eventually belongs to all later stages. In particular, under \eqref{pv:ordinary} alone, KL-inf is not a ceiling on the numerical exponent of a $p$-value.

\paragraph{If an exact numerical limit is prescribed.}
Extend $g$ by zero on $\mathcal P$. There exists an ordinary asymptotic $p$-value with $-n^{-1}\log p_n\to g(Q)$ in probability at every alternative if and only if (i) the consistent tests $D_n$ of Proposition~\ref{pv:weakprop} exist and (ii) a single nonnegative statistic $T_n$ consistently estimates the extended $g$ at every law in $\mathcal P\cup\mathcal Q$ (with the usual meaning at infinity). For necessity take $T_n=-n^{-1}\log p_n$. At a null, \eqref{pv:ordinary} implies $P^n(p_n\le e^{-n\eta})\to0$ for every $\eta>0$. Conversely, output $e^{-nT_n}$ on $D_n$ and one otherwise. On each positive-rate alternative $D_n$ occurs with probability tending to one. At each zero-rate alternative the resulting normalized negative log lies between zero and $T_n$.

There is also a testing formulation of (ii). Put $h=g/(1+g)$ with $h=1$ at infinity. For every rational $0<a<b<1$, one must be able to distinguish $\{h\le a\}$ from $\{h\ge b\}$ consistently at each fixed law. An estimator gives such tests by thresholding at $(a+b)/2$. Conversely, start from the interval $[0,1]$ and test at its two trisection points. Retain the left two thirds for a low decision and the right two thirds for a high decision. When $h$ is in the middle third either decision retains it. Use the same $n$ observations at each node and take, for example, $n$ steps. For every fixed depth $d$, consistency at the finitely many relevant nodes makes the probability of losing $h$ by depth $d$ tend to zero. All later estimates remain in the retained interval of length $(2/3)^d$. Letting $d$ increase gives a consistent estimate of $h$, hence of $g$ in the extended sense.

\subsection{Calibration at shrinking levels}

For exponentially small significance levels, control of the \emph{relative} rejection probability gives a stronger guarantee. Definitions~3.1 and~3.5 of \cite{Ignatiadis} say that a strongly asymptotic $p$-value eventually has zero additive error and vanishing multiplicative error at each fixed $P$. In terms of $F_{n,P}$ this is precisely
\begin{equation}\label{pv:relative}
 \limsup_{n\to\infty}\sup_{0<u<1}\frac{F_{n,P}(u)}{u}\le1
 \qquad(P\in\mathcal P).
\end{equation}
For uniformly strongly asymptotic validity take $\sup_{P\in\mathcal P}\sup_{0<u<1}$ inside the limit. To see the difference from an additive bound, consider a singleton null under which $p_n=e^{-n}$ with probability $1/n$ and $p_n=1$ otherwise. Its largest positive additive excess is at most $1/n$, yet $F_{n,P}(e^{-n})/e^{-n}=e^n/n$.

For purposes of log growth we can use eventual superuniformity at all levels, meaning
\begin{equation}\label{pv:all}
 \exists\,N(P)\quad\forall n\ge N(P)\quad\forall u\in(0,1):
                    \quad P^n(p_n\le u)\le u .
\end{equation}
This implies \eqref{pv:relative}. Conversely, take $p_n\in[0,1]$ (values above one may be capped) and any fixed $c>1$. For all sufficiently large $n$ at each $P$, \eqref{pv:relative} gives $F_{n,P}(u)\le cu$ for every $u$. Hence $\min(1,cp_n)$ satisfies \eqref{pv:all}, and the absolute change in the normalized negative log at positive $p_n$ is at most $(\log c)/n$. At $p_n=0$ both rates are infinite. The two requirements therefore yield the same attainable rates.

\begin{theorem}[Simultaneous rates for e-values and $p$-values]\label{pv:main}
The following three statements are equivalent.
\begin{enumerate}
\item A single sequence $E_n\ge0$ with $\limsup_n\mathbb E_{P^n}E_n\le1$ at every $P\in\mathcal P$ reaches $g$ at every $Q\in\mathcal Q$, using normalized log $n^{-1}\log E_n$.
\item A single $p_n$ satisfying \eqref{pv:all} reaches $g$ at every $Q\in\mathcal Q$.
\item There is an increasing cover $\mathcal P_m\uparrow\mathcal P$. For each positive rational $r$, there is a countable cover $(\mathcal A_{r,j})_j$ of $\{Q\in\mathcal Q:g(Q)>r\}$ such that for every $m,j$ with both groups nonempty there exist a block length $k$, an event $D$ on $k$ observations, and $0<a<b<1$ satisfying
\begin{equation}\label{pv:binary}
 \sup_{P\in\mathcal P_m}P^k(D)\le a,\qquad
 \inf_{Q\in\mathcal A_{r,j}}Q^k(D)\ge b,\qquad
 \frac{\operatorname{kl}(b,a)}{k}>r.
\end{equation}
Here $\operatorname{kl}(b,a)=b\log(b/a)+(1-b)\log((1-b)/(1-a))$.
\end{enumerate}
The same criterion characterizes almost sure lower growth under each $Q^\infty$, and it also characterizes asymptotic e-processes in the one-stream data filtration with the optional guarantee \eqref{eq:process-tail}.
\end{theorem}

Condition \eqref{pv:binary} is stated entirely in terms of ordinary binary tests. A group of alternatives witnessing a particular rate must work for every $m$. The test and block length may change with $m$. Keeping $\mathcal P_m=\mathcal P$ for every $m$ gives the corresponding requirement for validity at every sample size, closely related to countable rate recovery in \cite{RamdasChar}.

\begin{proof}
\emph{Conversion between evidence and $p$-values.} Divide an asymptotic e-value by two, giving an e-value with expectation at most one eventually at each null law. Its reciprocal capped at one satisfies \eqref{pv:all} by Markov's inequality. Conversely the decreasing function
\[
 f(u)=\frac{2}{u(2+\log(1/u))^2},\quad 0<u\le1,
 \qquad \int_0^1 f(u)\,du=1 ,
\]
converts a superuniform $p$-value into an e-value by stochastic dominance \cite{VovkWang}. Take $E_n=\min\{f(p_n),e^{n^2}\}$, with $f(0)=\infty$. If $p_n\le e^{-ns}$, then $\log f(p_n)\ge ns-2\log(2+ns)+\log2$. Every finite lower growth rate is therefore preserved. These conversions apply to both convergence criteria.

\emph{Necessity of the binary tests.} After dividing by two as above, let $\mathcal P_m$ consist of the nulls for which $\mathbb E_{P^n}E_n\le1$ for every $n\ge m$. For $r>0$, group the alternatives with $g(Q)>r$ by rational $s>r$, rational $b$ with $0<b<1$ and $bs>r$, and $N$ for which $Q^n(E_n\ge e^{ns})\ge b$ for all $n\ge N$. These countably many groups cover the required alternatives because one can take $r<s<g(Q)$. For any $m$ and all sufficiently large $k\ge\max(m,N)$, the event $D=\{E_k\ge e^{ks}\}$ satisfies \eqref{pv:binary} with $a=e^{-ks}$. Indeed Markov bounds the null probability, and $\operatorname{kl}(b,e^{-ks})\ge bks-\log 2$.

\emph{Sufficiency and almost sure growth.} The block bet
\[
                 B=\frac ba\mathbf1_D+\frac{1-b}{1-a}\mathbf1_{D^c}
\]
has expectation at most one on $\mathcal P_m$ and expected log at least $\operatorname{kl}(b,a)$ throughout $\mathcal A_{r,j}$. Discard any initial empty null families. Enumerate all nonempty groups across $r,j$ as $\ell=1,2,\ldots$ (a finite list may be repeated). At stage $m$ choose bets $B_{m,\ell}$ for the first $m$ groups, all valid on $\mathcal P_m$. At each horizon $n$ in this stage, let $W_{m,\ell,n}$ be the product of the bet on $\lfloor n/k_{m,\ell}\rfloor$ consecutive disjoint blocks. Under each $P\in\mathcal P_m$ this product has expectation at most one. Use their mixture
\[
             E_n=\tfrac12+\sum_{\ell=1}^m 2^{-\ell-1}W_{m,\ell,n}.
\]
For fixed $m$ the first $m$ log bets have bounded ranges. Hoeffding's inequality and a union bound give an integer $N_m$ such that, for every $n\ge N_m$, all $m$ normalized log products exceed their respective expected log gains per observation minus $1/m$, with probability at least $1-n^{-2}$ under any i.i.d. sampling law. This includes the at most $k_{m,\ell}-1$ unused observations, whose normalized effect is uniformly negligible. Take the $N_m$ strictly increasing, use stage $m$ on $[N_m,N_{m+1})$, and hold one unit of cash before $N_1$. For each fixed null the expectation is at most one eventually. Under each fixed $Q$, Borel--Cantelli and the fixed positive weight of each included group yield almost sure lower growth at every rational $r<g(Q)$. If all target rates vanish, take $E_n=1$. For the process statement, give $E_n$ weight $1/[n(n+1)]$ at time $n$. As in Proposition~\ref{prop:time-mixtures}, the expected supremum over all $n\ge N$ tends to zero under each fixed null, and the normalized log changes by $o(1)$. Deterministic stopping times give the reverse implication.
\end{proof}

For finite $I(Q)$ the simple-null change-of-measure bound caps the rate in Theorem~\ref{pv:main} at $I(Q)$. Thus setting $g(Q)=(I(Q)-\varepsilon)_+$ gives the promised approximation at every alternative, and setting $g=I$ tests exact attainability. If one sequence of null families $\mathcal P_m$ works for all $\varepsilon=1,1/2,1/3,\ldots$, its countably many alternative covers can be pooled at each $r$ to obtain exact attainment. A fixed-alternative construction may depend on $Q$. The common covers specify precisely what is needed to use one procedure across $\mathcal Q$.

The model in Appendix~\ref{app:bounded-subclass} shows that the simultaneous condition can fail even for a positive tolerance. Use its improving replacements as $\mathcal P$ and take all candidate laws on $S$ as $\mathcal Q$. If $0<\varepsilon<\log2$, choose $\log2<t<\log4-\varepsilon$. At finite-support laws the KL upper bound forces the probability of $E_n\ge e^{nt}$ to tend to zero, whereas at infinite-support laws the required growth forces it to tend to one. Those probabilities are continuous in total variation for each $n$. The same dense-set argument used for \eqref{eq:jump} rules out this pointwise limit, and hence also rules out a corresponding calibrated $p$-value.

\subsection{Which reward classes admit an optimal bandit policy?}\label{sec:two-arm-binary}
We now apply the binary-test criterion to the ordered pair of arms in Theorem~\ref{thm:pair}. The observations have two laws, and the rate is measured per candidate pull. In the notation of Section~\ref{sec:pair}, the null and alternative consist of the joint stream laws
\[
\begin{aligned}
 \mathcal N_{i,a}&=\bigl\{\mathbb P_{P_i,P_a}:(P_i,P_a)\in\law^2,\ \mu(P_i)>\mu(P_a)\bigr\},\\
 \mathcal A_{i,a}&=\bigl\{\mathbb P_{P_i,P_a}:(P_i,P_a)\in\law^2,\ \mu(P_i)<\mu(P_a)\bigr\}.
\end{aligned}
\]
For an event $D$ based on $k$ candidate and $\ell$ comparison observations, $\mathbb P_{P_i,P_a}(D)=(P_i^k\otimes P_a^\ell)(D)$.

\begin{banditcorollary}[A criterion on the reward laws for optimal regret]\label{cor:bandit-binary}
Suppose $I(P_i,\mu(P_a))>0$ for every $\mathbb P_{P_i,P_a}\in\mathcal A_{i,a}$, allowing $+\infty$. Fix any finite $K\ge2$. A single anytime policy satisfying
\[
 \lim_{T\to\infty}\frac{\mathbb E_\nu N_i(T)}{\log T}
       =\frac{1}{I_i(\nu)}
 \quad\text{for every }\nu\in\law^K\text{ and every inferior arm }i
\]
exists if and only if the following condition on $\law$ holds.

There is an increasing cover $\mathcal N_{i,a,m}\uparrow\mathcal N_{i,a}$. For each rational $r>0$, there is a countable cover $(\mathcal A_{i,a,r,j})_j$ of
\[
 \{\mathbb P_{P_i,P_a}\in\mathcal A_{i,a}: I(P_i,\mu(P_a))>r\}
\]
such that for every $m,j$ with both groups nonempty there are integers $k,\ell\ge1$, a measurable rejection event $D$ based on $k$ candidate and $\ell$ comparison observations, and $0<\alpha<\beta<1$ with
\begin{align*}
 \sup_{\mathsf P\in\mathcal N_{i,a,m}}\mathsf P(D)&\le\alpha, &
 \inf_{\mathsf P\in\mathcal A_{i,a,r,j}}\mathsf P(D)&\ge\beta, &
 \frac{\kl(\beta,\alpha)}{k}&>r .
\end{align*}
The same condition characterizes existence of a common asymptotic e-process with \eqref{eq:process-tail} and \eqref{eq:process-growth}. Requiring $\mathcal N_{i,a,m}=\mathcal N_{i,a}$ for every $m$ characterizes existence of a common nonasymptotic e-process with that growth.
\end{banditcorollary}

\begin{proof}
By Theorem~\ref{thm:pair}, an attaining policy gives fixed-time statistics $E_n$ satisfying \eqref{eq:e-valid}--\eqref{eq:e-growth} on prefixes $(n,v_n)$. In the necessity proof of Theorem~\ref{pv:main}, group the null pairs by the starting size beyond which $\mathbb E_{P_i,P_a}(E_n/2)\le1$. Group the inferior pairs by the power of the events $\{E_k/2\ge e^{ks}\}$ at rational $s>r$, exactly as in that proof. These tests have the required size and power using $\ell=v_k$ comparison observations. For nonasymptotic input the same size bound holds over the whole null.

Conversely, repeat the binary bet from the proof of Theorem~\ref{pv:main} on $\lfloor n/k\rfloor$ disjoint blocks of $k$ candidate and $\ell$ comparison observations. The mean log gain per candidate observation on the specified alternatives is at least $\kl(\beta,\alpha)/k$. For each fixed test these repetitions use at most $v_n$ comparison observations for all sufficiently large $n$, since $v_n/n\to\infty$. At each stage only finitely many tests are active. Delay its starting size until every active test fits and the bounded-log concentration bound in Theorem~\ref{pv:main} holds. Its mixture proof gives one sequence with eventual null expectation at most one at each superior pair and almost sure lower rate $I(P_i,\mu(P_a))$ at every inferior pair. Time weighting gives \eqref{eq:process-tail}, and the candidate-only change of measure in Appendix~\ref{app:classical-growth} gives the matching upper rate. Theorem~\ref{thm:pair} now gives the policy. With the whole null at every stage each fixed-time mixture is already a nonasymptotic e-value, so the same time weighting gives a nonasymptotic e-process.
\end{proof}

The condition depends only on the reward class. It therefore applies to every finite number of arms as soon as it applies to one. Under the stated positivity assumption the armwise limits are also equivalent to attaining the classical total expected regret at every instance, by Theorems~\ref{thm:lower} and~\ref{thm:pair}.

\paragraph{Why joint weak lower semicontinuity suffices.}\label{sec:joint-lsc-proof}
We verify the special case stated at the end of Section~\ref{sec:pair} by taking $\mathcal N_{i,a,m}=\mathcal N_{i,a}$ in Corollary~\ref{cor:bandit-binary}. Fix $r>0$ and an inferior pair with $I(P_i,\mu(P_a))>r$. Choose a finite $s$ strictly between these numbers. Joint weak lower semicontinuity gives neighborhoods of $P_i$ and $P_a$ on whose product $\Psi(G,R)>s$ for $R\in\law$. Neighborhoods for weak convergence can be specified by finitely many open interval constraints on integrals of bounded continuous functions. Inside the given neighborhoods choose closed boxes $C_i,C_a$ specified by such constraints, with the pair in their interiors. Leave a positive margin in every defining interval between $C_a$ and the boundary of an enclosing open box $V_a$ still in the given comparison neighborhood. Choose smaller open boxes around the pair strictly inside $C_i,C_a$.

Use the event $D=\{\widehat P_{i,k}\in C_i,\ \widehat P_{a,\ell}\in C_a\}$, where the hats denote the empirical laws. For a null $(S,R)$ with $R\in V_a$, we have $\inf_{G\in C_i}D(G\Vert S)\ge s$. The convex empirical bound of \cite[Lemma~4.3]{RamGrowth} gives $S^k(\widehat P_{i,k}\in C_i)\le e^{-ks}$ since $C_i$ is closed and convex. Indeed, if this event has probability $p>0$, condition $S^k$ on it. The average of the conditional marginal laws belongs to $C_i$ by its defining moment constraints. The relative entropy of the conditional joint law from $S^k$ equals $-\log p$ and is at least $k\inf_{G\in C_i}D(G\Vert S)$ by the chain rule and convexity. If $R\notin V_a$, at least one comparison feature must deviate by a fixed amount to enter $C_a$. Hoeffding's inequality gives $R^\ell(\widehat P_{a,\ell}\in C_a)\le c_1 e^{-c_2\ell}$ uniformly in those $R$, with constants depending only on the boxes. Choose $\ell$ large enough relative to $k$ that this is at most $e^{-ks}$. On the smaller pair of open boxes the power tends uniformly to one as $k,\ell\to\infty$, again by Hoeffding's inequality. Choose $\beta<1$ with $\beta s>r$ and then $k$ large enough that the power is at least $\beta$ and $\kl(\beta,e^{-ks})\ge\beta ks-\log2>kr$. The smaller open boxes cover the alternatives at level $r$ and admit a countable subcover because the weak topology on pairs of laws is second countable. This proves the full-null criterion at every finite $r$, including for pairs with infinite information.

\section{Conclusion}\label{sec:conclusion}
The Burnetas--Katehakis bound specifies how often each inferior arm must be sampled. Theorem~\ref{thm:pair} and Corollary~\ref{cor:bandit-binary} determine when one anytime policy can meet those requirements on every instance of a product model with positive information numbers. The criterion depends only on the reward class. It asks whether finite two-arm tests have enough power, at their stated sizes, to earn every rate below the target per candidate pull. Turning those tests into bets gives a common e-process. Algorithm~\ref{alg:pointwise} uses its evidence to decide which arms to sample, including when the identity of the best arm is unknown. Conversely, an attaining policy supplies the tests.

The distinction between nonasymptotic and pointwise strongly asymptotic validity has a measurable cost in this problem. For a fixed i.i.d. alternative, the latter changes the supremal log growth rate from the limiting numeraire rate to KL-inf, and Theorem~\ref{pv:main} gives the additional condition for one procedure to reach prescribed rates at unknown alternatives. In the full Bernoulli, Gaussian and bounded models, a nonasymptotic process already supplies the evidence for optimal regret. Lemma~\ref{lem:countable-arm-model} gives a bounded subclass where the policy still matches the bound, but supplying evidence at the required rate depends on allowing the onset of validity to vary with the null law.

\paragraph{Acknowledgments.} Significant iteration with ChatGPT helped obtain these results, after which the author worked on the writing, both with ChatGPT and by hand.

\appendix
\section{Proof of the bandit characterization}\label{sec:pairproof}
To prove necessity in Theorem~\ref{thm:pair}, we run an attaining policy on data from just two arms and extract a fixed-sample statistic. For sufficiency, we convert such statistics into running comparisons and bound each source of regret in Algorithm~\ref{alg:pointwise}. We then give the countable-class construction and justify the choice of comparison sample size.

\subsection{Extracting two-arm evidence from a policy}\label{app:policy-e}

Suppose a policy attains \eqref{eq:pair-target} for one fixed number of arms $K_0\ge2$. The input to our construction consists of a sample of candidate rewards and an independent sample of comparison rewards. To simulate the policy, use a $K_0$-arm instance with arm laws $(P_i,P_a,\ldots,P_a)$. Give the policy the next unused candidate observation when it chooses arm 1 and the next unused comparison observation when it chooses any other label. Conditional on the history, each newly requested observation has exactly the distribution required by the policy. Thus the joint law of the actions and rewards, up to exhaustion of either sample, is that of the policy in this instance. This is where the assumption of a full product model enters.

We first build a binary test for each positive integer $b$ and each entry $r_j$ of a fixed enumeration of the positive rationals. This enumeration is used only to extract a statistic from a policy. Its candidate budget is $n_{b,j}=\lceil b/r_j\rceil$ and its comparison budget is $\lfloor b^{3/2}\rfloor$. For sufficiently large $b$, put
\[
 h=\lfloor b^{1/4}\rfloor,\qquad L=\log h,\qquad u=L^{-1/2},
 \qquad k=\left\lceil(1+4u)b/L\right\rceil .
\]
Simulate $k$ independent fresh runs of the policy for $h$ rounds each, concatenating the samples requested by successive runs. Mark one round uniformly at random in each run, independently of all rewards and policy randomization. Call the run a success if a comparison arm was chosen at that round. Declare the candidate inferior if the simulations finish within budget and at least $(1-u)k$ runs succeed. An attempt to draw beyond budget ends the test without a declaration. Set the test to zero for the finitely many initial $b$. For all large $b$, the comparison budget can never be exhausted, since $kh=O(b^{5/4})\le\lfloor b^{3/2}\rfloor$. Let $T_{b,j}$ be the conditional probability of a declaration given the two data samples, averaging over the simulated policy's randomization and the marked rounds. Consequently $T_{b,j}$ is a measurable function of the observed samples taking values in $[0,1]$.

For analysis, first imagine running the policies with unlimited samples. The marked-round indicator and the number of candidate observations in a run can be dependent. Their joint outcomes are independent across runs because each run draws fresh rewards and uses fresh randomization. If $\mu(P_i)>\mu(P_a)$, every comparison arm is suboptimal. The probability of one success therefore satisfies
\[
 q_h=\frac1h\sum_{c=2}^{K_0}\mathbb E_{(P_i,P_a,\ldots,P_a)}N_c(h)
           \le C_{P_i,P_a} L/h
\]
eventually, by \eqref{eq:pair-target} and the positivity assumption on the information numbers. Dropping the budget restriction can only increase the declaration probability. A union bound over subsets of successful runs bounds $\mathbb E_{P_i,P_a} T_{b,j}$ by $2^k q_h^{(1-u)k}$. If $q_h=0$ this bound is zero. Otherwise its logarithm is at most
\[
 k\{-L+\sqrt L+O_{P_i,P_a}(\log L)\}
      \le -b-b/\sqrt L
\]
for all large $b$. Since $b/\sqrt L\ge4\log b$ eventually, this gives
\begin{equation}\label{eq:extracted-size}
 \sup_{j\ge1}\mathbb E_{P_i,P_a}T_{b,j}\le e^{-b} b^{-4}
 \qquad\text{eventually at each fixed superior pair.}
\end{equation}

If $\mu(P_i)<\mu(P_a)$, let $C_\ell$ count candidate pulls in unrestricted run $\ell$. Fix $0<r_j<I(P_i,\mu(P_a))$. By \eqref{eq:pair-target} and $kL/b\to1$,
\[
 \limsup_{b\to\infty}\frac{1}{b}\mathbb E\sum_{\ell=1}^k C_\ell
 \le \frac{1}{I(P_i,\mu(P_a))}<\frac{1}{r_j}.
\]
Consequently the candidate budget eventually exceeds the expected number of requested draws by at least $c b$ for some $c>0$. The independent counts $C_\ell$ lie in $[0,h]$, so Hoeffding's inequality bounds the probability of exhaustion by $\exp\{-2c^2 b^2/(kh^2)\}$. The probability that a marked round fails is $\mathbb E C_1/h=O_{P_i,P_a}(L/h)\le u/2$ eventually. A second application of Hoeffding's inequality bounds the probability that more than a fraction $u$ of the runs fail by $\exp(-ku^2/2)$. The two exponents grow at least as fast as constant multiples of $b^{1/2}\log b$ and $b/(\log b)^2$, respectively. In particular,
\begin{equation}\label{eq:extracted-power}
 \mathbb E_{P_i,P_a}(1-T_{b,j})=O_{P_i,P_a,j}(b^{-6}).
\end{equation}

It remains to obtain a single statistic that works at every positive rate. For each input size $n$, write $b_j=\lfloor n r_j\rfloor$ and retain the indices
\[
 \mathcal J_n=\{j\le n:\ j\le b_j,\ \sqrt n\le b_j\le n^{4/3}\}.
\]
If $j\in\mathcal J_n$, the candidate budget $\lceil b_j/r_j\rceil$ is at most $n$ and the comparison budget $\lfloor b_j^{3/2}\rfloor$ is at most $n^2$. Thus all the tests below can be applied to prefixes of the two available samples. Define
\[
 E_n=\frac12\left(1+\sum_{j\in\mathcal J_n}2^{-j}e^{b_j}T_{b_j,j}\right).
\]
At any fixed superior pair, \eqref{eq:extracted-size} bounds the expected sum by $n^{-2}$ for all large $n$. This proves \eqref{eq:e-valid}. At a fixed inferior pair and any $0<s<I(P_i,\mu(P_a))$, choose $j$ with $s<r_j<I(P_i,\mu(P_a))$. Eventually $j\in\mathcal J_n$. By \eqref{eq:extracted-power} and Markov's inequality, $T_{b_j,j}\ge1/2$ with probability tending to one. On that event $\log E_n\ge b_j-(j+2)\log2$. Since $b_j/n\to r_j$, this proves the lower side of \eqref{eq:e-growth}. The following argument gives its upper side.

\subsection{The largest possible growth rate at an inferior arm}\label{app:classical-growth}
We bound the growth of the evidence just constructed by changing only the candidate law. This is the matching upper bound used in Theorem~\ref{thm:pair}.

Suppose \eqref{eq:e-valid} holds. Fix $P_i,P_a$ with $\mu(P_i)<\mu(P_a)$. For any $s>I(P_i,\mu(P_a))$, choose $S\in\mathcal L$ and $t<s$ with $\mu(S)>\mu(P_a)$ and $D(P_i\Vert S)<t$. Let $L_n$ be the log likelihood ratio of $P_i^{\otimes n}$ to $S^{\otimes n}$ on the candidate observations. The comparison law is $P_a$ in both experiments, so
\[
 \mathbb P_{P_i,P_a}(E_n\ge e^{ns})
 \le \mathbb P_{P_i,P_a}(L_n>nt)
       +e^{nt}\mathbb P_{S,P_a}(E_n\ge e^{ns}).
\]
The first term tends to zero by the law of large numbers. The second is $O(e^{-n(s-t)})$ by Markov's inequality and \eqref{eq:e-valid} at $(S,P_a)$. In fact the probability of $\{E_n\ge e^{ns},\ L_n\le nt\}$ is summable. Coupling the prefixes along two infinite streams, the strong law and Borel--Cantelli give an almost sure upper bound $s$ on the upper growth rate. Let $s$ decrease to $I(P_i,\mu(P_a))$. Together with the lower bound just proved, this establishes \eqref{eq:e-growth}. For an infinite information number the lower bound alone proves convergence to infinity in probability.

\subsection{Optional validity and growth of the running comparison}\label{app:running}
\paragraph{From fixed sample sizes to stopping times.}
First consider growth in probability. A deterministic time is a stopping time, so \eqref{eq:process-tail} implies \eqref{eq:e-valid}. Conversely, given
$E_n$ in \eqref{eq:e-valid}--\eqref{eq:e-growth}, set $M_0=1$ and
\[
 M_n=\frac{\min(E_n,e^{n^2})}{n(n+1)},\qquad n\ge1.
\]
The cap preserves every finite lower log growth rate and the discount costs
only $\log(n(n+1))/n$ per candidate observation. For each fixed superior
pair and all sufficiently large $N$,
\[
 \mathbb E_{P_i,P_a}\sup_{n\ge N}M_n
 \le \sum_{n\ge N}\frac{\mathbb E_{P_i,P_a} E_n}{n(n+1)}
 \le \frac2N .
\]
This bound holds even if the reported index depends on observations unavailable
at that index. If $E_n$ is an e-value under the whole comparison null at
every $n$, the same sum from $n=1$ is at most one, giving an e-process
at every finite stopping time. Taking $\tau=n$ proves the converse for nonasymptotic e-processes as well. This discount controls repeated inspection. To prove the almost sure growth in \eqref{eq:process-growth} and control the expected cost of delayed decisions, we next use fresh blocks.

\begin{proof}[Proof of Proposition~\ref{prop:running}]
Under a fixed superior pair, $\mathbb E B_h\le1$ for all sufficiently
large $h$ by \eqref{eq:e-valid}. The cap makes all earlier expectations
finite. Independence of the fresh blocks gives $\mathbb E V_j\le
C_{P_i,P_a}:=\prod_{h\ge1}\max(1,\mathbb E B_h)<\infty$. Summing
$\mathbb E Z_j$ yields \eqref{eq:running-tail}. For finite-sample valid
input every factor in the bound for $C_{P_i,P_a}$ equals one.

At an inferior pair choose $r<t<t'<I(P_i,\mu(P_a))$ and $\eta>0$
with $(1-\eta)t>r$. The independent failure indicators
$F_h=\mathbf1\{\log B_h<h t\}$ satisfy $\mathbb E F_h\to0$: when
$E_h^{(h)}\ge e^{h t'}$ and $h$ is sufficiently large, the capped and
rescaled value gives $\log B_h\ge h t'-\log4>h t$.
Consequently $s_j^{-1}\sum_{h\le j} h\mathbb E F_h\to0$.
Hoeffding's inequality, with summands of ranges $h$, gives eventually
\[
 \mathbb P\!\left(\sum_{h\le j}h F_h>\eta s_j\right)
 \le \exp\!\left(-\frac{\eta^2 s_j^2}{2d_j}\right)\le e^{-cj}.
\]
On the complementary event, successful blocks contribute at least
$(1-\eta)t s_j$ to $\log V_j$. Each remaining block contributes at
least $-\log2$. Thus $\log Z_j\ge(1-\eta)t s_j-j\log2-\log(j(j+1))$,
which exceeds $r s_j$ for all large $j$.
\end{proof}

Block $j$ can be evaluated as soon as the two arm counts reach $s_j,d_j$,
irrespective of which arm was pulled first. On the paired filtration,
one may display $Z_{J(n)}$ at size $n\ge1$, where
$J(n)=\max\{j:s_j\le n\}$, since $d_j\le s_j^2$. This is an
asymptotic e-process by \eqref{eq:running-tail} and a nonasymptotic e-process
for finite-sample valid input. Since $s_{j+1}/s_j\to1$,
\eqref{eq:running-power} and Borel--Cantelli give the same lower growth
rate almost surely at intermediate sizes. The likelihood-ratio upper bound in Appendix~\ref{app:classical-growth} also applies to this process, proving \eqref{eq:process-growth}, including the case of infinite information. In calendar time the policy
can inspect all completed blocks, even if rewards from the two arms
arrive in a different order. Equation~\eqref{eq:running-tail} controls
any selection among these blocks without a filtration assumption.
If a calendar-time process is displayed from the outset, give it value
one at time zero and zero at positive times before the first block is
complete. For finite-sample valid input, \eqref{eq:running-tail} at $L=1$ then gives nonasymptotic optional validity even in the full bandit filtration. For arbitrary sampling order on the square schedule, use the last completed $Z_j$ at counts $(u,v)$. If both counts exceed $\max(s_L,d_L)$, then $j\ge L$, so \eqref{eq:running-tail} bounds the stopped expectation by $C_{P_i,P_a}/L$ for every interleaving. Conversely, revealing prefixes in the deterministic order $(n,n^2)$ recovers \eqref{eq:process-tail} from the arbitrary-order formulation. The starting size counts observations of the two arms. Waiting without sampling them supplies no new evidence.

\subsection{Regret of the round-by-round policy}\label{app:e-policy}
The previous bounds control both kinds of pairwise comparison error. We now apply them to the arm counts generated by Algorithm~\ref{alg:pointwise}.

\begin{proof}[Proof of Theorem~\ref{thm:policy}]
Analyze Algorithm~\ref{alg:pointwise} using independent infinite reward
streams for all arms, generated before sampling. Every clipped estimate
and possible process value on a fixed pair is then well defined, even if
the policy never reaches that prefix. If all arms are optimal the regret is identically zero. Otherwise fix the instance and let $\Delta$ be its smallest positive gap.

\paragraph{Errors in the last step.}
For a fixed prefix length $h$ sufficiently large, the expected value
of each clipped reward differs from its arm mean by at most $\Delta/8$,
by dominated convergence. Hoeffding's inequality and a union bound give
\[
  \Pr_\nu\!\left(\max_{i\le K}|\widehat\mu_{i,h}
                -\mathbb E_\nu\widehat\mu_{i,h}|>\Delta/8\right)
   \le 2K\exp\!\left\{-\frac{h\Delta^2}{128\log^2(e+h)}\right\}.
\]
Outside this event every optimal arm ranks above every inferior arm. At
$h=\lceil\log^3(et)\rceil$ the exponent in absolute value grows faster
than $2\log t$. Hence the probabilities of errors in this ranking are
summable over $t$.

At round $t$ write $C=C_t$ and $N_i=N_i(t-1)$. If $C$ is optimal it is retained automatically. If $C$ is inferior,
setting an optimal rival aside requires $Z_j(i,a)\ge t\log^2(et)$ for some
strictly superior candidate $i$, inferior comparison arm $a$ and
index $j\ge1$ (the possible index zero is immaterial for $t>1$).
By \eqref{eq:running-tail} and Markov's inequality, the probability of
this event for any such pair and index is at most $c_\nu/(t\log^2(et))$
after summing over the finitely many pairs. This estimate allows the
index and the comparison arm to be selected using the observed data.
The expected total number of inferior pulls in line~\ref{algline:exploit} is finite, since
both the false-exclusion probabilities and the ranking-error probabilities are summable over $t$. Comparisons of tied
arms require no error control.

\paragraph{Exploratory pulls.}
Fix an inferior arm $i$ and choose $0<r<s<I_i(\nu)$.
For the proof only, group times by the integer $b=\lfloor\log(et)\rfloor$.
Define $j_b$ to be the first $j$ with $s_j\ge(b+1)/r$. Since $s_j=j(j+1)/2$
and $d_j$ has order $j^3$,
\[
 s_{j_b}=(b+1)/r+O_r(\sqrt b),\qquad
 j_b\asymp_r\sqrt b,\qquad d_{j_b}=O_r(b^{3/2})\le \lceil\log^3(et)\rceil
\]
for all large $b$ and all $t$ in the group. Call a group good if both of
the following hold on the presampled streams:
\begin{enumerate}[leftmargin=*,topsep=3pt,itemsep=2pt]
\item At each pilot length $\lceil\sqrt{\log(et)}\rceil$ in the group, the clipped estimates rank
      every optimal arm above every inferior arm.
\item For every optimal $a$ and every $j\ge j_b$,
      $\log Z_j(i,a)\ge s s_j$.
\end{enumerate}
There are at most two pilot lengths for a given $b$. Their error
probabilities are bounded by $O_\nu(\exp\{-c_\nu\sqrt b/(\log b)^2\})$.
For the second condition, sum \eqref{eq:running-power} from $j_b$ to
infinity over the finitely many optimal arms. Its failure probability
is $O_{\nu,r,s}(e^{-c_{\nu,r,s}\sqrt b})$. In particular the probability
that a group is bad is $O_{\nu,r,s}(b^{-6})$.

On a good group and for all large $b$, any exploratory pull of $i$ starts
with $N_i<s_{j_b}$, since $\lceil\sqrt{\log(et)}\rceil<s_{j_b}$ eventually. Line~\ref{algline:pilot} enforces the pilot cap. On line~\ref{algline:comparator} the comparison arm is optimal. On line~\ref{algline:retain}, whenever $N_i\ge s_{j_b}$
and $N_C\ge \lceil\log^3(et)\rceil$, we have $J(N_i,N_C)\ge j_b$ and
\[
 \log Z_{J(N_i,N_C)}(i,C)\ge s s_{j_b}\ge (s/r)(b+1)
                              >\log t+2\log\log(et).
\]
The last inequality holds eventually since $s/r>1$ and $\log(et)<b+1$.
Thus $i$ is set aside for that round. Pre-pull counts for $i$ are
distinct integers over the whole experiment. All good groups together
therefore cost at most $(\log T)/r+O_r(\sqrt{\log(eT)})$ exploratory
pulls up to $T$.

In any bad group an exploratory pull of $i$ always starts at a count
below $\lceil\log^3(et)\rceil\le\lceil(b+1)^3\rceil$. Hence the total number of such
pulls in that group is at most $\lceil(b+1)^3\rceil$, however many
rounds the group contains. Their expected sum is finite by the
$O_{\nu,r,s}(b^{-6})$ bound. Adding the contribution from line~\ref{algline:exploit} and the
finitely many initial groups yields
\[
   \limsup_{T\to\infty}\frac{\mathbb E_\nu N_i(T)}{\log T}
      \le \frac1r .
\]
Let $r$ increase to $I_i(\nu)$, or diverge if $I_i(\nu)=\infty$. This
proves the required upper bounds at all inferior arms, hence consistency.
Theorem~\ref{thm:lower} gives the reverse inequality. Summing the armwise equalities with weights $\Delta_i(\nu)$ gives the regret limit. Corollary~\ref{cor:native-process} proves the claim for the direct comparisons by the same counting argument.

\end{proof}

\subsection{Simultaneous attainment for a countable class}\label{app:countable}
We next construct the common two-arm evidence that supplies the input to the policy for a countable reward class.
\begin{proof}[Proof of Lemma~\ref{lem:countable-arm-model}(a)]
List the superior pairs as $H_j=(S_j,T_j)$ and the inferior pairs as $G_\ell$.
If all means are equal, take the constant process one. Otherwise both lists are nonempty. A finite list may be repeated.
A positive-weight mixture of all arm laws dominates them. Relative to its
product on the two samples, let $h_{j,n}$ and $g_{\ell,n}$ be the densities
of the respective experiments of sizes $(n,n^2)$. For $m\ge1$ put
\[
 F_{m,n}=\min\left\{e^{n^2},
    \frac{\sum_{\ell\ge1}2^{-\ell}g_{\ell,n}}
         {\max_{j\le m}h_{j,n}}\right\}.
\]
Set the ratio to infinity for positive numerator and zero denominator, and
take $0/0=0$. For $j\le m$, integration against $h_{j,n}$ gives
$\mathbb E_{H_j}F_{m,n}\le1$.

Fix $G_\ell=(P_i,P_a)$. Under its two infinite streams, if $T_j=P_a$,
$n^{-1}\log(g_{\ell,n}/h_{j,n})$ tends to $D(P_i\Vert S_j)\ge
I(P_i,\mu(P_a))$. If $T_j\ne P_a$, it tends to infinity: the comparison
sample contributes $n$ times a mean log likelihood ratio tending to
$D(P_a\Vert T_j)>0$, and the candidate contribution has a nonnegative
extended limit. These likelihood-ratio laws of large numbers include
infinite divergence by truncating the positive part (the negative part is
integrable); a singular observation makes the ratio infinite thereafter.
For fixed $m$, bounding the numerator below by $2^{-\ell}g_{\ell,n}$ thus
gives almost sure lower growth at least $I(P_i,\mu(P_a))$.
Choose increasing $N_m$ so that for all $n\ge N_m$ the probability of
growth below $\min\{m,I(P_i,\mu(P_a))\}-1/m$ is at most $1/m$ for
each of the first $m$ inferior pairs. Use $F_{m,n}$ on
$N_m\le n<N_{m+1}$ and one before $N_1$. Each superior pair is eventually
covered. At each inferior pair the lower growth follows by construction,
and the likelihood-ratio upper bound in Appendix~\ref{app:classical-growth}
gives the asserted fixed-size limit. The independent-block construction in Appendix~\ref{app:budgets} transfers this statistic to any superlinear comparison schedule and gives almost sure growth and asymptotic optional validity. At a pair of information zero, the same construction has $\log A_n\ge-k\log2$ with $k/n\to0$. This supplies the lower bound zero there, and Appendix~\ref{app:classical-growth} gives the upper bound.
\end{proof}

\subsection{Changing the comparison sample size}\label{app:budgets}

\paragraph{Transferring evidence between comparison schedules.}
Suppose a statistic $E_h$ satisfies \eqref{eq:e-valid}--\eqref{eq:e-growth} using $h$ candidate observations and $a_h$ comparison observations, with each $a_h$ finite. We construct an asymptotic e-process with the same rate using $n$ and $v_n$ observations whenever $v_n/n\to\infty$. The construction depends only on the two schedules and the given statistic.

Take $h=h(n)$ to be the largest integer $h\le\sqrt n$ such that $a_h/h\le v_n/n$. Use value one at the finitely many initial sizes where there is no such integer. Every fixed $h$ is eventually eligible, so $h(n)\to\infty$. The two samples contain $k=\lfloor n/h\rfloor$ disjoint blocks of lengths $(h,a_h)$, since $kh\le n$ and $ka_h\le v_n$. Also $kh/n\to1$ and $k\ge\sqrt n-1$. Write $E_h^{(\ell)}$ for the input statistic on block $\ell$, and put
\[
 B_{h,\ell}=\tfrac12+\tfrac14\min\{E_h^{(\ell)},e^{h^2}\},\qquad
 A_n=\prod_{\ell=1}^{k}B_{h,\ell},\qquad
 M_n=\frac{A_n}{n(n+1)},\qquad M_0=1 .
\]
At a fixed superior pair $\mathbb E E_h\le2$ eventually. Independence within each row gives $\mathbb E A_n\le1$ for all sufficiently large $n$. Consequently $\mathbb E\sup_{j\ge N}M_j\le1/N$ for all sufficiently large $N$, proving \eqref{eq:process-tail}.

Fix an inferior pair and $0<r<s<t<I(P_i,\mu(P_a))$. The probability of $E_h<e^{ht}$ tends to zero. On its complement $\log B_{h,\ell}\ge hs$ for all sufficiently large $h$, and on every outcome $\log B_{h,\ell}\ge-\log2$. Choose $\eta>0$ so that $(1-\eta)s>r$. Hoeffding's inequality for the independent block indicators shows that the probability of more than $\eta k$ blocks earning less than $hs$ is at most $e^{-\eta^2 k/2}$ eventually. This is summable over $n$. Almost surely, for all sufficiently large $n$,
\[
 \frac{\log M_n}{n}\ge
 \frac{kh}{n}(1-\eta)s-\frac{k\log2+\log(n(n+1))}{n}>r.
\]
Let $r$ increase to the information number, using a countable sequence. The candidate-only likelihood-ratio bound in Appendix~\ref{app:classical-growth} applies to every comparison sample size, giving the upper limit as well. The argument also covers infinite information. Taking $a_h=h^2$ gives the forward transfer. Conversely, a process on $(h,v_h)$ supplies a fixed-size statistic by deterministic stopping, and taking $a_h=v_h$ with target $n^2$ gives the reverse transfer.

For arbitrary sampling order, report $M_{J(u,v)}$ where $J(u,v)=\max\{j\ge1:j\le u,\ v_j\le v\}$, with value zero until this set is nonempty and initial value one at $(0,0)$. At $(n,v_n)$ the index equals $n$. Whenever both counts are at least $\max(L,v_L)$, the index is at least $L$. The preceding expected-supremum bound then controls every choice of sampling order and stopping time. Conversely, observing the prefixes in the prescribed order recovers the paired process.

\paragraph{The Gaussian obstruction.}
Let the candidate and comparison means be $x<y$ and both variances equal the known $\sigma^2$. Suppose along a subsequence $v_n/n\to c<\infty$. For each fixed superior pair of means $u>w$, the log likelihood ratio of the true pair $(x,y)$ to $(u,w)$, divided by $n$, converges almost surely along this subsequence to
\[
 d_c(u,w)=\frac{(x-u)^2+c(y-w)^2}{2\sigma^2}.
\]
This follows from the Gaussian likelihood formula and the strong law, including when $v_n$ stays bounded and $c=0$. The change-of-measure proof of Appendix~\ref{app:classical-growth}, applied now to both arms, bounds the almost sure upper growth rate along the subsequence by $d_c(u,w)$ for every statistic satisfying \eqref{eq:e-valid}. Taking the infimum over a countable dense set of strict null pairs gives
\[
 \inf_{u>w}d_c(u,w)=\frac{c}{1+c}\frac{(y-x)^2}{2\sigma^2}.
\]
Indeed the boundary minimizer has $u=w=(x+cy)/(1+c)$ and is approached by strict null pairs. If $v_n/n$ fails to tend to infinity, it has a subsequence with a finite limit, so the full bandit rate cannot hold in this Gaussian model.

To see sharpness when $v_n/n\to c\in(0,\infty)$, put $q_n=(1/n+1/v_n)^{-1}$ and $D_n=\bar Y_{v_n}-\bar X_n$. For a probability measure $W$ of full support on $(0,\infty)$, consider
\[
 E_n=\int_0^\infty\exp\{q_n(\lambda D_n-\lambda^2\sigma^2/2)\}\,dW(\lambda).
\]
Under the null, $D_n$ has nonpositive mean and variance $\sigma^2/q_n$, so each integrand has expectation at most one. At $(x,y)$, $D_n\to y-x$ almost surely and $q_n/n\to c/(1+c)$. Maximizing the exponent bounds the integral above, while integration over a small interval about $\lambda=(y-x)/\sigma^2$ gives the matching lower bound. Discounting by $1/[n(n+1)]$ gives an e-process with the same exponent. When $c=0$, the constant process one attains the upper bound zero.

\section{E-processes for Bernoulli, Gaussian, and bounded rewards}\label{sec:examples}
Section~\ref{sec:pairsampling} takes a two-sample e-process as input. We construct that input for three common reward models, first for prescribed sample sizes and then for the arm counts observed under adaptive sampling.

Let $X_1,\ldots,X_n$ be observations from arm $i$ and $Y_1,\ldots,Y_{n^2}$ independent observations from arm $a$. Write $\mu_i=\mu(P_i)$, $d=\mu(P_a)$, and $I(P_i,d)=\inf_{S:\mu(S)>d}D(P_i\Vert S)$ with $S$ in the specified reward class. Large evidence favors $\mu_i<d$. The larger sample from arm $a$ lets us estimate $d$ without paying a first-order price in the exponent per observation of arm $i$. The following examples show three ways to do this. All sample means are taken over the indicated observations.

\subsection{Estimating the comparison mean for Bernoulli rewards}

Here $I(P_i,d)=\operatorname{kl}(\mu_i,d)$ for $\mu_i<d<1$, where $\operatorname{kl}$ denotes Bernoulli relative entropy. When $d=1$ the improving family is empty and $I(P_i,1)=+\infty$. These are the familiar information numbers behind Bernoulli KL-UCB \cite{Cappe}.

For a proposed comparison mean $m\in(0,1)$, let $S_n=\sum_{j=1}^n X_j$ and define
\[
 L_n(m)=\int_0^1 u^{S_n}
       \left(\frac{1-um}{1-m}\right)^{n-S_n}\,du .
\]
Each integrand is the likelihood ratio for Bernoulli mean $um$ against mean $m$. Its one-observation factor decreases with the observed reward, so its expectation is at most one at every mean at least $m$. Independence gives the same validity for $L_n(m)$.

Estimate $m$ from the comparison arm by clipping $\bar Y$ to
$[1/(n+2),1-1/(n+2)]$, and call the result $m_n$. The plug-in statistic is $E_n=L_n(m_n)$. If $\mu_i>d$, then for all sufficiently large $n$, Hoeffding's inequality gives $\Pr(m_n>\mu_i)\le \exp[-c n^2]$ for some $c>0$ depending on the fixed means. Conditional on $m_n\le\mu_i$, the preceding e-value bound applies. Since $L_n(m_n)\le(n+2)^n$, we obtain
\[
 \mathbb E_{P_i,P_a} E_n\le 1+(n+2)^n e^{-c n^2}=1+o(1).
\]
Finite-sample validity can fail for this particular plug-in rule. At $n=1$, $d=0$, and $\mu_i=1/8$, one has $m_1=1/3$ and $\mathbb E E_1=37/32$.

For $\mu_i<d<1$, $m_n\to d$ almost surely. At any fixed $u\in(0,1)$ the normalized log integrand converges to
$\operatorname{kl}(\mu_i,d)-\operatorname{kl}(\mu_i,ud)$, locally uniformly in $u$. Integrating over a small interval around $u$ and then taking $ud\to\mu_i$ gives the lower growth bound $\operatorname{kl}(\mu_i,d)$, including $\mu_i=0$ by a limit. Maximizing the integrand over all Bernoulli alternatives gives the upper bound $\exp\{n\operatorname{kl}(S_n/n,m_n)\}$. For $d=1$, $m_n=1-1/(n+2)$ and integrating over $1/4\le u\le1/2$ gives normalized log tending to infinity since $S_n/n\to\mu_i<1$. Thus the plug-in statistic has precisely the required growth. For a general superlinear comparison sample $v_n$, clip instead to $[\epsilon_n,1-\epsilon_n]$ with $\epsilon_n=\min\{1/3,\exp(-\sqrt{v_n/n})\}$. Then the exceptional contribution to the expectation is at most $\epsilon_n^{-n}e^{-c v_n}=o(1)$, and $\epsilon_n\to0$ preserves the same lower growth argument. The discounted plug-in statistic $L_n(m_n)/[n(n+1)]$ satisfies \eqref{eq:process-tail} on paired prefixes by the same summation used in the proof of Theorem~\ref{thm:pair}. Appendix~\ref{sec:running-examples} gives a Bernoulli e-process valid from the first pull and under adaptive interleaving of the arms.

\subsection{A Gaussian e-process with known variance}
Suppose both reward laws are Gaussian, with unrestricted means and known common variance $\sigma^2>0$. At step $j$ of the paired filtration, one new candidate reward and $2j-1$ new comparison rewards become available. Average the $2j-1$ comparison rewards with indices $(j-1)^2+1,\ldots,j^2$, and let $G_j$ be that average minus $X_j$. Then the $G_j$ are independent Gaussian variables with mean $\delta=d-\mu_i$ and variance $\omega_j^2=\sigma^2(1+1/(2j-1))$. Let $W$ be a probability measure giving positive mass to every open subinterval of $(0,\infty)$. Take $M_0=1$ and
\[
 M_n=\int_0^\infty \exp\left\{\sum_{j=1}^n
              \frac{h G_j-h^2/2}{\omega_j^2}\right\}\,dW(h).
\]
For a fixed $h$, each factor has conditional expectation $\exp(h\delta/\omega_j^2)\le1$ at $\delta\le0$, given the prefixes through $j-1$. The mixture is therefore a nonnegative supermartingale in the filtration revealing one candidate observation and the next block of comparison observations per step. Under $\delta>0$, $n^{-1}\sum_{j\le n}\omega_j^{-2}\to\sigma^{-2}$ and $n^{-1}\sum_{j\le n}G_j/\omega_j^2\to\delta/\sigma^2$ almost surely, by the strong law for independent variables with bounded variances. Completing the square bounds its normalized log from above; integrating over any small neighborhood of $h=\delta$ gives the matching lower bound. Hence $n^{-1}\log M_n\to\delta^2/(2\sigma^2)=\inf_{u>d}D(P_i\Vert\mathcal N(u,\sigma^2))$ almost surely when $d>\mu_i$.

In particular, an inferior Gaussian arm with gap $\Delta_i(\nu)$ costs $2\sigma^2/\Delta_i(\nu)^2$ pulls per $\log T$. Multiplying by the gap gives its regret coefficient $2\sigma^2/\Delta_i(\nu)$.

\subsection[Comparing two one-sided bets for bounded rewards]{Comparing two one-sided bets for arbitrary rewards in $[0,1]$}

The arm laws may now be any distributions on $[0,1]$. For $\mu_i<d<1$ the information number depends on the entire law of arm $i$ through the identity
\begin{equation}\label{eq:bounded-example-dual}
 I(P_i,d)=\sup_{0<\lambda<1/(1-d)}
          \mathbb E_{P_i}\log\{1+\lambda(d-X)\}.
\end{equation}
This identity is due to Honda and Takemura \cite{Honda}. We give a derivation below. It also explains how to bet when neither arm mean is known.

Take any rational $m\in(0,1)$ and positive rational stakes $\lambda<1/(1-m)$, $\eta<1/m$. Compute the two payoffs
\[
 U_{i,n}(m,\lambda)=\prod_{j=1}^{n}\{1+\lambda(m-X_j)\},\qquad
 V_{a,n^2}(m,\eta)=\prod_{j=1}^{n^2}\{1+\eta(Y_j-m)\}.
\]
The first bets on arm $i$ having mean below $m$ and the second on arm $a$ having mean above $m$. Give every admissible rational triple a positive weight $w_{m,\lambda,\eta}$, with weights summing to one, and set
\begin{equation}\label{eq:bounded-example-bet}
 E_n=\sum_{m,\lambda,\eta} w_{m,\lambda,\eta}
        \min\{U_{i,n}(m,\lambda),V_{a,n^2}(m,\eta)\}.
\end{equation}
The minimum requires both directions of evidence. If $\mu_i\ge d$, either $\mu_i\ge m$ or $d\le m$ for each $m$. Accordingly, at least one of the two payoffs has expectation at most one. Their minimum and the mixture are therefore e-values at every sample size. The mixture is finite everywhere because the first payoff is at most $2^n$ for $m\le1/2$, and the second is at most $2^{n^2}$ for $m>1/2$.

If $\mu_i<m<d$, choose $\eta>0$ small enough that $\mathbb E_{P_a}\log(1+\eta(Y-m))>0$. Such a choice is possible since the derivative at zero is $d-m$. The strong law makes $n^{-1}\log V_{a,n^2}\to+\infty$, while $n^{-1}\log U_{i,n}\to\mathbb E_{P_i}\log\{1+\lambda(m-X)\}$. Both limits hold simultaneously for the countable collection of bets. Taking one mixture term at a time, letting $m\uparrow d$, and optimizing over $\lambda$ gives the lower bound \eqref{eq:bounded-example-dual}. This is also the upper growth bound by change of measure against each fixed improving law for arm $i$. If $d=1$, let $m\uparrow1$ through rationals and take $\lambda=1/[2(1-m)]$. The candidate payoff factor is $1/2+(1-X)/[2(1-m)]$. Its expected log tends to infinity because $P_i(X<1)>0$, and the same argument yields infinite limiting growth. For Bernoulli observations the optimizing stake in \eqref{eq:bounded-example-dual} is $\lambda=(d-\mu_i)/(d(1-d))$, with an endpoint limit for $\mu_i=0$. Substitution gives $\operatorname{kl}(\mu_i,d)$, so \eqref{eq:bounded-example-bet} also provides a nonasymptotic e-value for the Bernoulli example.

For a numerical comparison, suppose the best mean is $3/4$ and an inferior arm has mean $1/2$. If that arm always returns $1/2$, maximizing \eqref{eq:bounded-example-dual} gives $I_i(\nu)=\log2$. If instead it returns independent fair coin flips, the same formula gives $I_i(\nu)=\tfrac12\log(4/3)$. The more variable of these two arms needs almost five times as many exploratory pulls to achieve optimal regret, despite the identical mean gap.

\paragraph{Proof of the bounded information formula.}
Write $f_\lambda(x)=1+\lambda(d-x)$ and $b=1/(1-d)$. For a law $S$ with mean at least $d$, $\mathbb E_S f_\lambda\le1$. The entropy variational inequality gives $\mathbb E_{P_i}\log f_\lambda\le D(P_i\Vert S)$. Conversely let $\lambda_*$ maximize the concave function $g(\lambda)=\mathbb E_{P_i}\log f_\lambda$ on $[0,b]$. A maximum exists by upper semicontinuity, and $g'(0)=d-\mu_i>0$. At an interior maximum $g'(\lambda_*)=0$ implies $\mathbb E_{P_i}(1/f_{\lambda_*})=1$. Thus $dS=dP_i/f_{\lambda_*}$ is a probability law with mean $d$ and $D(P_i\Vert S)=g(\lambda_*)$. If the maximum is at $b$, then $P_i\{1\}=0$ and
$\mathbb E_{P_i}(1/f_b)\le1$ by Fatou's lemma, since
$\mathbb E_{P_i}(1/f_\lambda)=1-\lambda g'(\lambda)\le1$ for $0<\lambda<b$. Add the remaining probability mass to $dP_i/f_b$ at $1$. The resulting law has mean $d$, since $f_b(x)=(1-x)/(1-d)$, and again its divergence is $g(b)$. Values at $b$ are approached from the left by concavity and upper semicontinuity. Finally, mixing the constructed $S$ with an arbitrarily small mass at $1$ strictly raises its mean and increases the divergence by at most minus the log of the retained weight. This proves \eqref{eq:bounded-example-dual} with the strict mean improvement used by the bandit bound.

\subsection{Nonasymptotic e-processes after each individual pull}\label{sec:running-examples}
The paired Gaussian process above waits for both prescribed prefixes. In the bandit experiment an arm may instead be pulled repeatedly before the other arm is sampled. It is useful to have a process that updates immediately in this larger filtration.
For bounded rewards, the minimum in \eqref{eq:bounded-example-bet} permits arbitrary interleaving of the two streams. At candidate and comparison counts $(u,v)$, calculate
\[
 M^{i,a}(u,v)=\sum_{m,\lambda,\eta} w_{m,\lambda,\eta}
   \min\{U_{i,u}(m,\lambda),V_{a,v}(m,\eta)\},
 \qquad M^{i,a}(0,0)=1,
\]
with empty products equal to one. Fix a null pair $\mu_i\ge d$. For each triple, choose the $U$ process if $\mu_i\ge m$ and the $V$ process otherwise. The chosen one-arm wealth is a nonnegative supermartingale in the full bandit filtration. It is held constant on rounds that sample a different arm, and the next reward of its arm is independent of the observed history. The mixture of these chosen wealths dominates $M^{i,a}(N_i(t),N_a(t))$ at every time and starts at one. Thus $\mathbb E M^{i,a}(N_i(\tau),N_a(\tau))\le1$ for every finite stopping time $\tau$, including when previous evidence influenced the draws. On any prefixes $(n,v_n)$ with $v_n/n\to\infty$, each positive comparison log gain per observation is multiplied by $v_n/n$ in the growth calculation. Thus the same bounded-reward proof gives the full information rate. This also provides an e-process for Bernoulli rewards.

There is an equally direct Gaussian process for arbitrary interleaving. In the same minimum construction use rational $m\in\mathbb R$, $\lambda,\eta>0$, with positive summable weights of total one, and the two one-arm wealths
\[
 U_{i,s}=\exp\bigl\{\lambda\textstyle\sum_{j\le s}(m-X_j)
                     -s\lambda^2\sigma^2/2\bigr\},\qquad
 V_{a,u}=\exp\bigl\{\eta\textstyle\sum_{j\le u}(Y_j-m)
                     -u\eta^2\sigma^2/2\bigr\}.
\]
The same dominating-supermartingale argument gives optional validity under adaptive sampling. At an inferior pair, take $\mu_i<m<d$ and $0<\eta<2(d-m)/\sigma^2$. Along $(s,u)=(n,v_n)$ with $v_n/n\to\infty$, the comparison wealth has log divided by $n$ tending to infinity. The candidate wealth earns $\lambda(m-\mu_i)-\lambda^2\sigma^2/2$ per pull in the limit. Maximizing over $\lambda$ and taking $m\uparrow d$ recovers $(d-\mu_i)^2/(2\sigma^2)$. The change-of-measure bound in Appendix~\ref{app:classical-growth} gives the matching upper rate.

\begin{corollary}[Using the running comparisons directly]\label{cor:native-process}
For the Gaussian and bounded one-arm wealths above (including Bernoulli rewards), let $M^{i,a}(u,v)$ denote the mixture of minima after $u$ candidate and $v$ comparison observations. At every fixed inferior pair and every finite $0<s<I(P_i,\mu(P_a))$, there are $c,C>0$ such that eventually
\[
 \Pr_{P_i,P_a}\!\left\{\inf_{u\ge n,\ v\ge n^2}
                 \log M^{i,a}(u,v)< ns\right\}\le C e^{-cn}.
\]
Algorithm~\ref{alg:pointwise} can consequently compare the wealth at the \emph{actual} sample counts directly with its current threshold, updating it after each pull. No blocking or discounting of these processes is needed.
\end{corollary}
\begin{proof}
Choose a single rational triple of weight $w>0$ with candidate expected log gain $d_i>s$ and comparison expected log gain $d_a>0$. Existence follows from the growth calculations above, including the limiting case $\mu(P_a)=1$ for bounded rewards. Write $S_u$ and $T_v$ for the two cumulative log gains of this triple. Their increments are bounded for bounded rewards and Gaussian for Gaussian rewards. The usual one-sided exponential bounds for independent sums, summed over all $u\ge n$ and all $v\ge n^2$, show that except with probability $C e^{-cn}$,
\[
 S_u\ge u(d_i+s)/2\quad(u\ge n),\qquad T_v\ge v d_a/2\quad(v\ge n^2).
\]
For large $n$ both bounds exceed $ns-\log w$. The mixture is at least $w\exp\{\min(S_u,T_v)\}$, proving the display. This estimate controls data-dependent observation counts on the same reward streams. For the reverse error, at any fixed superior pair the calendar-time e-process has expectation at most one regardless of the predictable choices of arms. The probability that it exceeds $t\log^2(et)$ at round $t$ is therefore at most $1/[t\log^2(et)]$, which is summable in $t$. For exploration, at a log-time group $b$ in Appendix~\ref{app:e-policy} take $n=\lceil(b+1)/r\rceil$ with $r<s<I_i(\nu)$. The comparison count on line~\ref{algline:retain} of Algorithm~\ref{alg:pointwise} is at least $\lceil\log^3(et)\rceil\ge n^2$ eventually. The displayed bound holds for all candidate counts above $n$ on one event, with failure probability $O(e^{-cn})$. Thus the same counting argument proves \eqref{eq:pair-target} for the direct update.
\end{proof}

\paragraph{Checking lower semicontinuity.}\label{app:regular-examples}
Fix a comparison mean $d$. For any law $G$ on the observation space, put $\Phi_d(G)=\inf_{S\in\law:\,\mu(S)>d}D(G\Vert S)$. For the full Bernoulli and bounded models with $d<1$, this infimum is unchanged if $\mu(S)\ge d$. Indeed, mixing a boundary law $S$ with mass $\varepsilon$ at one raises its mean and increases $D(G\Vert S)$ by at most $-\log(1-\varepsilon)$. The enlarged null is weakly compact, so $\Phi_d$ is weakly lower semicontinuous. At $d=1$ the strict improving family is empty. The only tied candidate is $\delta_1$, and $D(P_i\Vert\delta_1)=\infty$ for every inferior $P_i$. Corollary~\ref{cor:native-process} handles this infinite rate directly.

For $Q=\mathcal N(\mu,\sigma^2)$ with $\mu<d$, the Gaussian half-line of improving means is unbounded, yet $\Phi_d$ is weakly lower semicontinuous at $Q$. To see this, take $G_j\Rightarrow Q$ and nearly minimizing means $s_j>d$ along any subsequence on which $\Phi_d(G_j)$ has a finite limit. These means are bounded. Otherwise, on a further subsequence the Gaussian null probabilities of a fixed bounded interval with positive $Q$-mass tend to zero, while the $G_j$ probabilities there tend to the positive $Q$ probability. Binary data processing would force the divergences to infinity. Pass to $s_j\to s\ge d$ and use joint weak lower semicontinuity of relative entropy to bound the limiting divergence below by $D(Q\Vert\mathcal N(s,\sigma^2))\ge(d-\mu)^2/(2\sigma^2)=\Phi_d(Q)$. These arguments also give the joint lower semicontinuity used in Section~\ref{sec:pair}. For bounded or Bernoulli laws $R_j\Rightarrow P_a$ implies $\mu(R_j)\to d$. Any weak limit of nearly minimizing improving laws along a subsequence has mean at least $d$, by compactness and continuity of the mean. Joint lower semicontinuity of relative entropy gives the stated bound, also at $d=1$ for an inferior candidate. For known-variance Gaussians, weak convergence of $R_j$ within the family implies convergence of its mean, so the same argument with $s_j>\mu(R_j)$ gives $s\ge d$.

In all three models the two-arm process above uses a mixture over candidate separating means. Under each null pair, including ties, at least one of the two one-sided bets for each separating mean is valid. This gives a common process under adaptive sampling.

\section{A bounded subclass with no simultaneously optimal policy}\label{app:bounded-subclass}
The countable-class construction raises the question of whether positive information already suffices in an arbitrary class. The following counterexample was stated after Lemma~\ref{lem:countable-arm-model}. It shows why the common process in Theorem~\ref{thm:pair} is a substantive condition even when all its information numbers are strictly positive. It suffices to take two arms.

Fix a countably infinite set $S\subset[0,1/4]$. Let $\law$ contain exactly the point mass $\delta_{1/3}$, all laws supported on $S$, and the following two types of laws:
\[
       \tfrac14 G+\tfrac34\delta_1\quad (G(S)=1),\qquad
       \tfrac12 F+\tfrac12\delta_1\quad (F(S)=1,\ F\text{ finitely supported}).
\]
Take arm $a$ to have law $\delta_{1/3}$ and arm $i$ to have law $P_i$ supported on $S$. Both laws, like all other laws in the model, are unknown to the policy. Precisely the last two classes can make $i$ better than $a$. Their divergences from $P_i$ are $\log4+D(P_i\Vert G)$ and $\log2+D(P_i\Vert F)$, respectively. Consequently
\begin{equation}\label{eq:jump}
 I_i(\nu)=\begin{cases}\log2,&P_i\text{ has finite support},\\
                         \log4,&P_i\text{ has infinite support}.
          \end{cases}
\end{equation}
Every other inferior pair in the product model also has positive information. Indeed, on $[0,1]$ a change of mean by at least $\Delta>0$ requires total variation distance at least $\Delta$, so Pinsker's inequality gives divergence at least $2\Delta^2$.

No policy can attain \eqref{eq:jump} in the sense of \eqref{eq:pair-target} for all $P_i$. The space of laws on $S$ is complete in total variation (it is a closed subset of $\ell^1$). Both finite- and infinite-support laws are dense there, by truncation and by mixing in an arbitrarily small amount of a full-support law. For fixed $T$, the function $P_i\mapsto\mathbb E_\nu N_i(T)/\log T$ is continuous in this metric: it is the expectation of a bounded function of at most $T$ rewards of arm $i$ and independent randomization, and product total variation is at most $T$ times one-observation total variation. Pointwise attainment would give a sequence of continuous functions converging everywhere to $1/I_i(\nu)$, a function with no point of continuity. This contradicts the Baire category theorem, which gives a dense set of continuity points for any such pointwise limit on a complete metric space. Thus positivity of the information numbers alone cannot replace the common-statistic condition in Theorem~\ref{thm:pair}.

\section{Log growth under four notions of asymptotic e-validity}\label{app:four-notions}

The bandit characterization uses the full expected payoff under each fixed null law at late stopping times. What growth rate would result from truncating the payoff, or from requiring uniformity over the null? We compare the four fixed-time definitions of \cite{Ignatiadis} and their sequential counterparts, then give the constructions that pass from one to the other. Throughout, $X_1,X_2,\ldots$ are i.i.d. on a standard Borel space, $\mathcal P$ is a nonempty null family, and $P^n=P^{\otimes n}$.

\subsection{Four definitions and their optimal rates}
\begin{definition}[Asymptotic e-variables]\label{defi:asymp_evariables_pvariables}
For each $n$, let $E^{(n)}$ be a measurable function of the first $n$ observations with values in $[0,\infty]$. Following Ignatiadis, Wang and Ramdas \cite[Definition~3.5 and Proposition~3.6]{Ignatiadis}, the sequence $(E^{(n)})$ is
\begin{enumerate}[label=(\roman*),leftmargin=*,itemsep=3pt]
\item \emph{asymptotic} for $\mathcal P$ if
 $\limsup_{n\to\infty}\mathbb E_{P^n}[E^{(n)}\wedge t]\le1$ for every $P\in\mathcal P$ and every $t>0$;
\item \emph{strongly asymptotic} if
 $\limsup_{n\to\infty}\mathbb E_{P^n}E^{(n)}\le1$ for every $P\in\mathcal P$;
\item \emph{uniformly asymptotic} if
 $\limsup_{n\to\infty}\sup_{P\in\mathcal P}\mathbb E_{P^n}[E^{(n)}\wedge t]\le1$ for every $t>0$;
\item \emph{uniformly strongly asymptotic} if
 $\limsup_{n\to\infty}\sup_{P\in\mathcal P}\mathbb E_{P^n}E^{(n)}\le1$.
\end{enumerate}
\end{definition}

\begin{definition}[Asymptotic e-processes at late stopping times]\label{def:four-processes}
Let $M=(M_n)_{n\ge0}$ be nonnegative and adapted to the data filtration, with $M_0=1$. For a null law $P$, let $\mathcal T_N(P)$ contain all stopping times $\tau\ge N$ that are finite $P^\infty$-almost surely. In the one-process convention of \eqref{eq:process-tail}, $M$ is
\begin{enumerate}[label=(\roman*),leftmargin=*,itemsep=3pt]
\item \emph{asymptotic} if, for each $P\in\mathcal P$ and $t>0$,
 $\limsup_{N\to\infty}\sup_{\tau\in\mathcal T_N(P)}\mathbb E_{P^\infty}[M_\tau\wedge t]\le1$;
\item \emph{strongly asymptotic} if, for each $P\in\mathcal P$,
 $\limsup_{N\to\infty}\sup_{\tau\in\mathcal T_N(P)}\mathbb E_{P^\infty}M_\tau\le1$;
\item \emph{uniformly asymptotic} if, for each $t>0$,
 $\limsup_{N\to\infty}\sup_{P\in\mathcal P}\sup_{\tau\in\mathcal T_N(P)}\mathbb E_{P^\infty}[M_\tau\wedge t]\le1$;
\item \emph{uniformly strongly asymptotic} if
 $\limsup_{N\to\infty}\sup_{P\in\mathcal P}\sup_{\tau\in\mathcal T_N(P)}\mathbb E_{P^\infty}M_\tau\le1$.
\end{enumerate}
\end{definition}
In each line, choosing $\tau=n$ recovers the corresponding fixed-time requirement. With the paired filtration and the null $\mathcal N_{i,a}$, line (ii) is precisely the definition used in Theorem~\ref{thm:pair}. The distinction from the triangular-array definition of \cite{PostHoc} is given after \eqref{eq:process-tail}.

For fixed-time e-values, the two truncated conditions in Definition~\ref{defi:asymp_evariables_pvariables} recover the exceptional-event formulation of \cite{Ignatiadis}. To see this, choose integers $t_n\uparrow\infty$ slowly enough that $\mathbb E(E^{(n)}\wedge t_n)\le1+o(1)$. This bounds the expectation restricted to $\{E^{(n)}\le t_n\}$, whose complement has probability at most $(1+o(1))/t_n$. The choice may depend on $P$ in (i) and is common to all $P$ in (iii). Conversely, a good event with restricted expectation $1+\varepsilon$ or less and complement of probability at most $\delta$ bounds each truncated expectation by $1+\varepsilon+t\delta$.

\begin{theorem}[Rates at a fixed alternative]\label{thm:four-growth}
Fix $Q\notin\mathcal P$ and allow the statistic to depend on $Q$. Write $I=\inf_{P\in\mathcal P}D(Q\Vert P)$ and let $\Gamma$ denote the limiting numeraire rate in \eqref{eq:fixed-numeraire}. The supremum of all $r\ge0$ for which
\[
 \liminf_{n\to\infty}\frac{1}{n}\log E^{(n)}\ge r\qquad Q^\infty\text{-almost surely}
\]
is given in the table. Each entry applies both to e-values in Definition~\ref{defi:asymp_evariables_pvariables} and to e-processes in Definition~\ref{def:four-processes}, with $M_n$ in place of $E^{(n)}$. The suprema are the same for lower rates in probability. The fixed-time proof follows below, and Proposition~\ref{prop:time-mixtures} gives the process result.
\begin{center}
\begin{tabular}{@{}ll@{}}
\toprule
Validity requirement & Supremal log growth per observation\\
\midrule
(i) Asymptotic & $+\infty$\\
(ii) Strongly asymptotic & $I$\\
(iii) Uniformly asymptotic & $+\infty$ if $\Gamma>0$, and $0$ if $\Gamma=0$\\
(iv) Uniformly strongly asymptotic & $\Gamma$\\
\bottomrule
\end{tabular}
\end{center}
In the two truncated rows an infinite rate is attained as a limit. In (iv) the rate $\Gamma$ is attainable. The finite endpoint $I$ in (ii) can fail to be attained.
\end{theorem}

\begin{proof}
\emph{Pointwise truncation.}
The $Q$-typical events $A_n$ in \eqref{eq:Q-typical} occur eventually $Q$-almost surely. Each fixed $P\in\mathcal P$ has $D(Q\Vert P)>0$, so $P^n(A_n)\to0$, even if $I=0$. Set $E^{(n)}=1+(e^{n^2}-1)\mathbf1_{A_n}$. Its truncated expectation is at most $1+tP^n(A_n)$ for every $t>0$, while its normalized log equals $n$ eventually under $Q$. For the full expectation in (ii), Theorem~\ref{thm:fixed-growth} gives the supremum $I$, and Proposition~\ref{prop:kl-sphere} proves the endpoint claim.

\emph{Uniform truncation.}
If (iii) admits a positive lower rate in $Q$-probability, then $A_n=\{E^{(n)}\ge e^{\sqrt n}\}$ has $Q^n(A_n)\to1$. For each fixed $t>0$, eventually $E^{(n)}\wedge t\ge t\mathbf1_{A_n}$, giving $\limsup_n\sup_P P^n(A_n)\le1/t$. Letting $t\to\infty$ gives uniform convergence to zero. Thus for some $k$, $D=A_k$ satisfies $a:=\sup_P P^k(D)<Q^k(D)$. The bet $B=1+\lambda(\mathbf1_D-a)$ has null expectation at most one. For small $\lambda>0$ it is strictly positive and has $\mathbb E_{Q^k}\log B>0$, since the derivative at zero is $Q^k(D)-a$. Hence $\Gamma>0$.

Conversely, if $\Gamma>0$, take a bounded-log bet $B$ from \eqref{eq:fixed-numeraire} with $\mathbb E_{Q^k}\log B=k\rho>0$. Its product $V_n$ over $\lfloor n/k\rfloor$ disjoint blocks has null expectation at most one. By the strong law $A_n=\{V_n\ge e^{n\rho/2}\}$ occurs eventually under $Q$, and Markov's inequality gives $\sup_P P^n(A_n)\le e^{-n\rho/2}$. The preceding payoff on $A_n$ therefore satisfies (iii) and achieves infinite growth. When $\Gamma=0$, the constant one attains zero.

\emph{Uniform control of the full expectation.}
Let $c_n=\max\{1,\sup_P\mathbb E_{P^n}E^{(n)}\}$. By (iv), $c_n\to1$. Dividing by $c_n$ whenever it is finite and using one otherwise gives a nonasymptotic e-value with the same lower rate. Thus the upper bound $\Gamma$ in Section~\ref{sec:fixed-growth} applies, also in probability. To attain it, choose bounded-log block bets with rates tending to $\Gamma$. Mix their disjoint-block products with positive weights summing to one. The mixture is a nonasymptotic e-value at each $n$. By the strong law, almost surely its lower rate is at least that of each product, since the corresponding mixture weight is fixed. If $\Gamma<\infty$, cap the mixture at $e^{n\Gamma}$ to obtain convergence. For $\Gamma=\infty$ the lower bound gives divergence.
\end{proof}

\paragraph{Which notions measure evidence growth?}
The table points to the two strong notions as the natural choices when the aim is to quantify the rate at which evidence accumulates. Their optimal rates equal KL-inf under pointwise validity and the limiting numeraire rate under uniform validity. With a fixed truncation, once a test distinguishes the alternative consistently, its payoff on rejection can be made arbitrarily large without changing asymptotic validity. The size of that payoff then reflects a choice by the statistician. For the example in Proposition~\ref{prop:kl-sphere}, the four entries are $+\infty,1,0,0$, respectively. Each fixed null law is distinguishable from the alternative, but null laws approximate $Q$ arbitrarily closely in total variation. This prevents the uniformly consistent tests needed by (iii).

\paragraph{Growth in mean.}
In the example of Proposition~\ref{prop:kl-sphere}, let $D_n$ require that each of the first $m=\lfloor n/2\rfloor$ disjoint pairs has first observation equal to one and second observation different from one. If $p=P\{1\}$, then $P^n(D_n)=[p(1-p)]^m\le4^{-m}$, with equality under $Q$. Paying $\exp(n8^m)$ on $D_n$ and one otherwise satisfies (iii). The normalized log payoff tends to zero almost surely under $Q$, yet its expectation is $2^m\to\infty$. The table concerns sample-path growth.

\subsection{From fixed times to stopping times}\label{app:time-mixtures}
The upper bounds in Theorem~\ref{thm:four-growth} carry over immediately to processes by taking deterministic stopping times. To obtain the reverse direction we must protect against a choice of reporting time made after observing the data.

\begin{proposition}[Converting e-values to e-processes]\label{prop:time-mixtures}
For either strong notion, a deterministic mixture over reporting times converts any sequence of e-values into an e-process of the same kind and preserves its normalized log growth up to $o(1)$. For either truncated notion this time mixture can fail even for an input with optimal growth. In the i.i.d. model, evaluating the input on independent blocks instead gives a process of the corresponding kind. If the input has a nonnegative limiting log rate in probability at an alternative, the block construction has the same limit almost surely there. It also preserves prescribed nonnegative lower rates, simultaneously at every alternative for which the input has that lower rate in probability.
\end{proposition}

\begin{proof}
\emph{Full expectations.}
Choose $w_n>0$ with $\sum_{n\ge1}w_n=1$ and $-\log w_n=o(n)$, for example $w_n=1/[n(n+1)]$. Give the statistic for time $k$ weight $w_k$ and display its payoff only at $k$. The resulting time mixture is
\[
 M_0=1,\qquad M_n=\sum_{k\ge1}w_k E^{(k)}\mathbf1_{\{k=n\}}=w_nE^{(n)},\quad n\ge1 ,
\]
where only the term $k=n$ is evaluated. Its normalized log differs from that of $E^{(n)}$ by $n^{-1}\log w_n$. For every null law,
\[
 \sup_{\tau\in\mathcal T_N(P)}\mathbb E_{P^\infty}M_\tau
 \le \mathbb E_{P^\infty}\sup_{n\ge N}M_n
 \le \sum_{n\ge N}w_n\mathbb E_{P^n}E^{(n)}.
\]
Under (ii) the right side tends to zero for each $P$, and under (iv) it does so uniformly in $P$. For nonasymptotic fixed-time e-values the sum from $N=1$ is at most one, giving a nonasymptotic e-process in the natural filtration. A mixture that retains recent payoffs, $\sum_{k=\lceil n/2\rceil}^{n}w_kE^{(k)}$, also preserves lower rates by domination, and its tail is bounded by the same sum starting at $\lceil N/2\rceil$. Retaining \emph{all} past payoffs permanently requires care with asymptotic validity. For example, $E^{(1)}=2/w_1$ and $E^{(n)}=1$ for $n\ge2$ satisfy (iv), but the cumulative mixture is always at least two.

\emph{Failure under truncation.}
Take $P$ uniform on $[0,1]$ and $Q$ uniform on $[0,1/2]$. Let $A_n$ occur if all of $X_1,\ldots,X_n$ lie in $[0,1/2]$ or if $X_n\le1/n$. Pay $E^{(n)}=e^{n^2}$ on $A_n$ and one elsewhere. Since $P^n(A_n)\le2^{-n}+1/n$, both truncated fixed-time conditions hold for the singleton null. Under $Q$, $A_n$ is certain, so the input attains infinite growth. Under $P$, however, the events $\{X_n\le1/n\}$ are independent. For $N\ge2$, stop at their first occurrence in $[N,N^2]$, or at $N^2$ if there is none. A hit occurs with probability $1-(N-1)/N^2$. At a hit $M_\tau=w_\tau e^{\tau^2}$, so for every fixed $t>1$ the stopped truncated expectation tends to $t$. This violates (i) and (iii) for processes.

\emph{Independent blocks under truncation.}
At time $n$ set $h=\lfloor\sqrt n\rfloor$, $k=\lfloor n/h\rfloor$. Evaluate the same $E^{(h)}$ on each of the first $k$ disjoint blocks of size $h$. Let $Z_n$ be the lower median of their $h^{-1}\log^+ E^{(h)}$ values, where $\log^+x=\log\max(1,x)$. Report
\[
 M_n=\begin{cases}
       \exp(nZ_n),&Z_n\ge h^{-1/2},\\
       1,&Z_n<h^{-1/2}.
     \end{cases}
\]
At a fixed null, $P^h(E^{(h)}\ge e^{\sqrt h})\to0$. Indeed, for each fixed $t>0$ the limsup of this probability is at most $1/t$ by truncation. The same argument is uniform under (iii). Once the probability is at most $1/4$, Hoeffding's inequality gives $P^\infty(M_n>1)\le e^{-k/8}$. These bounds are summable in $n$. Consequently for each $t>0$,
\[
 \sup_{\tau\in\mathcal T_N(P)}\mathbb E_{P^\infty}(M_\tau\wedge t)
       \le 1+t\sum_{n\ge N}P^\infty(M_n>1).
\]
The tail sum tends to zero, uniformly in (iii).

At an alternative with lower rate $r>0$, for each $0<s<r$ a single block exceeds $s$ in normalized log with probability at least $3/4$ eventually. The probability that its median falls below $s$ is at most $e^{-k/8}$. Borel--Cantelli gives $\liminf_n n^{-1}\log M_n\ge r$ almost surely, including $r=\infty$. The lower bound zero is automatic. For a finite limit $r\ge0$, apply the upper-tail argument to each $s>r$ as well. The vanishing threshold then gives convergence to $r$. The construction uses neither the null law nor the alternative.
\end{proof}

Thus all four fixed-time suprema and their endpoint statements in Theorem~\ref{thm:four-growth} hold for the corresponding processes. For the strong notions the time mixture itself suffices. It preserves the input's mode of convergence. In the bandit problem, the block construction in Section~\ref{sec:processbuild} additionally controls how long Algorithm~\ref{alg:pointwise} can wait for evidence to cross its threshold.

\paragraph{One sequence for unknown alternatives.}
For either truncated definition and any prescribed lower rates $g(Q)$, let $\mathcal Q_+=\{Q:g(Q)>0\}$. A single sequence attains these lower rates if and only if there are tests $A_n$ such that $Q^n(A_n)\to1$ at each $Q\in\mathcal Q_+$ and
\[
 P^n(A_n)\to0\quad(P\in\mathcal P)\quad\text{in (i)},\qquad
 \sup_{P\in\mathcal P}P^n(A_n)\to0\quad\text{in (iii)}.
\]
For necessity, threshold the statistic at $e^{\sqrt n}$ as above. For sufficiency, pay $e^{n^2}$ on $A_n$ and one otherwise. This is a fixed-time truncated e-value with infinite lower rate in probability throughout $\mathcal Q_+$. Proposition~\ref{prop:time-mixtures} gives a single process with the same infinite lower rate almost surely throughout $\mathcal Q_+$ and nonnegative growth elsewhere. For (ii), Theorem~\ref{pv:main} gives the criterion for the prescribed rates $g(Q)$. For (iv), take $\mathcal P_m=\mathcal P$ at every stage of that theorem. Rescaling by $c_n$ gives nonasymptotic validity for necessity, and the block mixtures for sufficiency are nonasymptotic e-values. Time weighting gives the corresponding optional validity in both strong cases.

\paragraph{Growth along a fixed row of the Chugg et al. array.}\label{app:chugg-rows}
The diagonal in Section~\ref{sec:pair} evaluates a procedure after $m$ candidate observations. Requiring growth as $k\to\infty$ for each fixed starting size $m$ is a different requirement. Even this interpretation of the distribution-uniform array cannot recover the bandit rate in Lemma~\ref{lem:countable-arm-model}(b). To see why, fix $\log2<s<\log4$ and suppose each row grows at rate $\log4$ in probability under $(U,\delta_1)$. Partition $[0,1]$ into disjoint Borel sets $B_m$ of $U$-mass $b_m>0$. For each $m$, choose $k_m\ge m$ so that the event
\[
 D_m=\{X_1\in B_m,\ A_{k_m}^{(m)}\ge e^{s k_m}\}
\]
has probability at least $b_m/2$ under $(U,\delta_1)$ and $(b_m/2)e^{k_m(s-\log2)}\ge m$. The single stopping rule $\tau=k_m$ on $\{X_1\in B_m\}$, and $\tau=1$ otherwise, is finite and is chosen after the first observation. At horizon $k_m$, the nulls $(R_j,\delta_1)$ converge in total variation to $(R,\delta_1)$ from the proof of Lemma~\ref{lem:countable-arm-model}(b), and $R^{\otimes k_m}\ge2^{-k_m}U^{\otimes k_m}$. Hence
\[
 \sup_j\mathbb E_{R_j,\delta_1} A_{\tau\vee m}^{(m)}
 \ \ge\ e^{s k_m}\sup_j\mathbb P_{R_j,\delta_1}(D_m)
 \ \ge\ (b_m/2)e^{k_m(s-\log2)}\ge m .
\]
This violates distribution-uniform validity for that one stopping rule.


\begin{thebibliography}{99}
\bibitem{LaiRobbins} T. L. Lai and H. Robbins (1985). \href{https://doi.org/10.1016/0196-8858(85)90002-8}{Asymptotically efficient adaptive allocation rules}. \emph{Advances in Applied Mathematics} 6, 4--22.
\bibitem{Burnetas} A. N. Burnetas and M. N. Katehakis (1996). \href{https://doi.org/10.1006/aama.1996.0007}{Optimal adaptive policies for sequential allocation problems}. \emph{Advances in Applied Mathematics} 17, 122--142.
\bibitem{Garivier} A. Garivier, P. M\'enard and G. Stoltz (2019). \href{https://doi.org/10.1287/moor.2017.0928}{Explore first, exploit next: the true shape of regret in bandit problems}. \emph{Mathematics of Operations Research} 44, 377--399.
\bibitem{Cappe} O. Capp\'e, A. Garivier, O.-A. Maillard, R. Munos and G. Stoltz (2013). \href{https://doi.org/10.1214/13-AOS1119}{Kullback--Leibler upper confidence bounds for optimal sequential allocation}. \emph{Annals of Statistics} 41, 1516--1541.
\bibitem{Honda} J. Honda and A. Takemura (2015). \href{https://www.jmlr.org/papers/v16/honda15a.html}{Non-asymptotic analysis of a new bandit algorithm for semi-bounded rewards}. \emph{Journal of Machine Learning Research} 16, 3721--3756.
\bibitem{Switch} A. Garivier, H. Hadiji, P. M\'enard and G. Stoltz (2022). \href{https://www.jmlr.org/papers/v23/20-717.html}{KL-UCB-switch: optimal regret bounds for stochastic bandits from both a distribution-dependent and a distribution-free viewpoints}. \emph{Journal of Machine Learning Research} 23(179), 1--66.
\bibitem{Gupta} P. Gupta, A. Sethi and S. Agrawal (2026). \href{https://arxiv.org/abs/2610.18055}{Reliable scale-free bandits via empirical likelihood}. arXiv:2610.18055.
\bibitem{SAVI} A. Ramdas, P. Gr\"unwald, V. Vovk and G. Shafer (2023). \href{https://doi.org/10.1214/23-STS894}{Game-theoretic statistics and safe anytime-valid inference}. \emph{Statistical Science} 38, 576--601.
\bibitem{PostHoc} B. Chugg, E. Gauthier, M. I. Jordan, A. Ramdas and I. Waudby-Smith (2026). \href{https://arxiv.org/abs/2603.08002}{Post-Hoc Large-Sample Statistical Inference}. arXiv:2603.08002.
\bibitem{Ignatiadis} N. Ignatiadis, R. Wang and A. Ramdas (2024, revised 2025). \href{https://arxiv.org/abs/2409.19812}{Asymptotic and compound e-values: multiple testing and empirical Bayes}. arXiv:2409.19812.
\bibitem{Massiani} P.-F. Massiani, S. Schulze and M. Mollenhauer (2026). \href{https://arxiv.org/abs/2604.19353}{Asymptotic e-processes}. arXiv:2604.19353.
\bibitem{VovkWang} V. Vovk and R. Wang (2021). \href{https://doi.org/10.1214/20-AOS2020}{E-values: calibration, combination and applications}. \emph{Annals of Statistics} 49, 1736--1754.
\bibitem{RamGrowth} A. Ram and A. Ramdas (2026). \href{https://arxiv.org/abs/2604.25280}{The optimal betting wealth growth rate}. arXiv:2604.25280.
\bibitem{RamdasChar} A. Ramdas (2026). \href{https://arxiv.org/abs/2609.05752}{A complete characterization of sequential testability and change detectability in i.i.d. models}. arXiv:2609.05752.
\bibitem{Zhu} S. Zhu, B. Chen, P. Yang and Z. Chen (2019). \href{https://proceedings.mlr.press/v89/zhu19b.html}{Universal hypothesis testing with kernels: asymptotically optimal tests for goodness of fit}. \emph{Proceedings of Machine Learning Research} 89, 1544--1553.
\bibitem{Bahadur} R. R. Bahadur (1960). \href{https://doi.org/10.1214/aoms/1177705894}{Stochastic comparison of tests}. \emph{Annals of Mathematical Statistics} 31, 276--295.
\end{thebibliography}
\end{document}